\documentclass[10pt,twocolumn,letterpaper]{article}
\usepackage[T1]{fontenc}
\usepackage[utf8]{inputenc}
\usepackage[letterpaper,left=0.70in,right=0.70in,top=0.70in,bottom=0.75in,columnsep=0.25in]{geometry}
\usepackage{times}

\usepackage{graphicx,xcolor,amsmath,amssymb,booktabs}
\usepackage{microtype}
\usepackage{array}
\usepackage{cuted}
\usepackage{caption}
\usepackage[numbers,sort&compress]{natbib}
\definecolor{linkblue}{rgb}{0.16,0.34,0.53}
\usepackage[breaklinks,colorlinks,allcolors=linkblue]{hyperref}
\hypersetup{pdftitle={CommunityWeaver: Hierarchical Generation of Connected Indoor-Outdoor Communities for Embodied AI},pdfauthor={Yiji Chen, Yuchen Xi, Youhan Xie, Zhengjie SHU, Lai Jiang, Xincheng Tang, Ruigang Yang}}
\newcommand{\paperauthors}{Yiji Chen$^{1}$\quad Yuchen Xi$^{1}$\quad Youhan Xie$^{1}$\quad Zhengjie SHU$^{2}$\\[3pt]
Lai Jiang$^{1}$\quad Xincheng Tang$^{1}$\quad Ruigang Yang$^{1}$}
\newcommand{\paperaffiliations}{$^{1}$Shanghai Jiao Tong University\qquad $^{2}$University of Hong Kong}

\begin{document}
\raggedbottom
\twocolumn[{
\begin{minipage}{\textwidth}
\centering
{\LARGE\bfseries CommunityWeaver: Hierarchical Generation of Connected\\[3pt]
Indoor-Outdoor Communities for Embodied AI\par}
\vspace{10pt}
{\normalsize\paperauthors\par}
\vspace{6pt}
{\small\paperaffiliations\par}
\vspace{12pt}
\includegraphics[width=\linewidth]{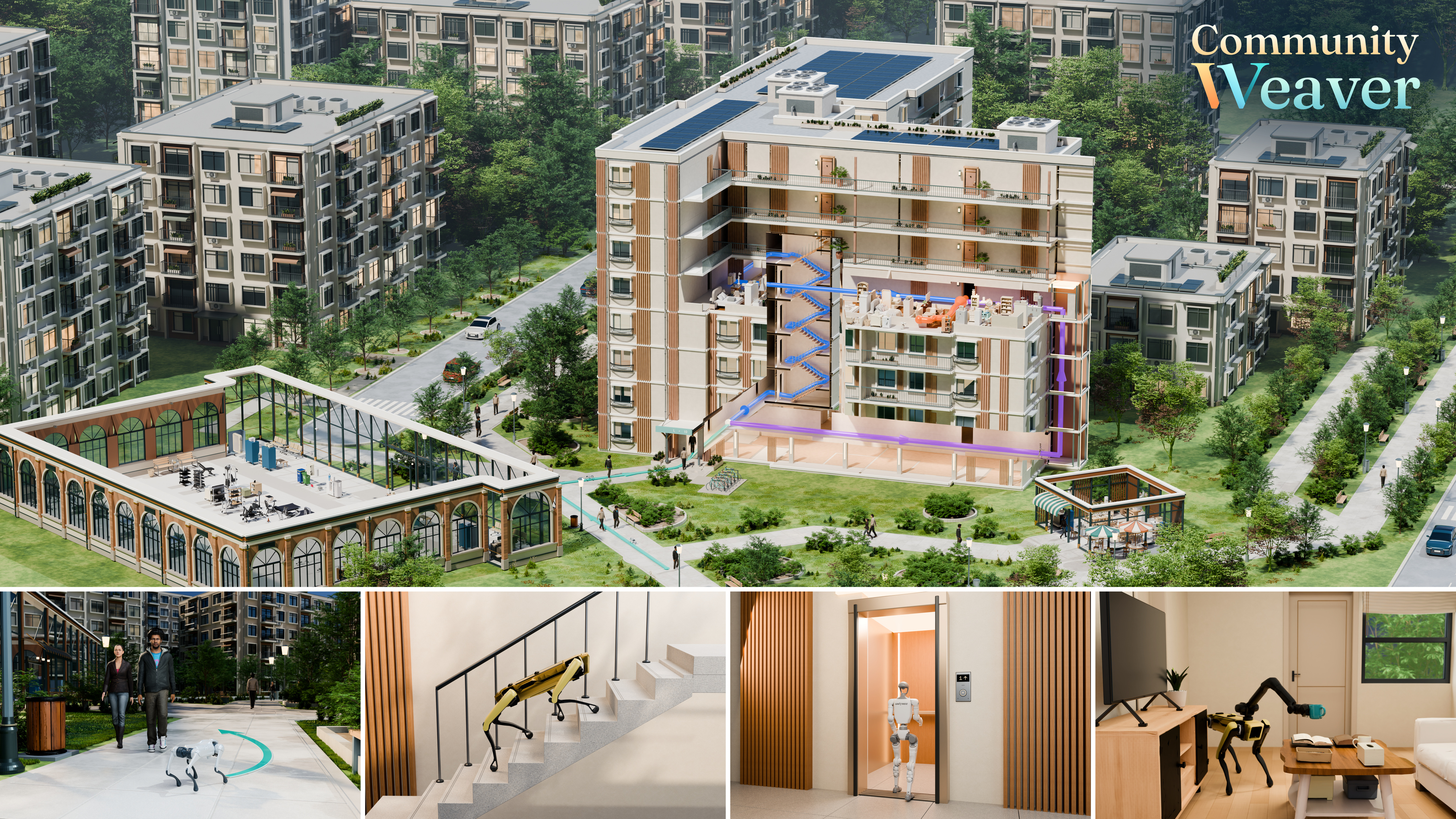}
\captionof{figure}{\textbf{A continuous route from the street to a furnished home.} Colored paths link the outdoor walkway to an apartment through the building entrance and shared circulation. The cutaway shows how streets, buildings, floors, apartments, rooms, and objects fit together. From left to right, the four views illustrate pedestrian avoidance, stair climbing, elevator entry, and grasping a mug. CommunityWeaver supplies over \textbf{30,000} simulation-ready assets and generates more on demand. Annotations specify metric scale, collision geometry, physical parameters, contact and support regions, and clearances.}
\label{fig:teaser}\label{fig:community-overview}
\vspace{10pt}
\end{minipage}
}]
\begin{abstract}
A central challenge in embodied AI is generating connected spaces for navigation and objects that respond to physical contact. We present CommunityWeaver, a hierarchical framework that turns a road-layout reference and building requirements into furnished residential communities. It connects pedestrian paths to apartments through interactive doors, corridors, stairs, and elevators, with pedestrians moving indoors and outdoors. CommunityWeaver provides over 30,000 simulation-ready assets and generates more on demand. Each asset combines a metrically scaled mesh, collision geometry, and estimated physical properties such as mass and friction. Support annotations and clearances guide the assembly of functional groups, which agents refine through visual, physical, and accessibility checks. Among five generators, CommunityWeaver achieves the highest mean scores for completeness (8.65), Q-Align (4.40), and whole-home aesthetics (7.00). Mean object stability reaches 98.89\% in simulation. Five vision-language agents complete 57 of 100 standalone navigation trials. Across 50 agent--route pairs, simplifying interactions raises building entry from 56\% to 92\%, while target-apartment entry changes from 12\% to 16\%.
\end{abstract}

\section{Introduction}
\label{sec:intro}
Everyday activities often unfold across multiple spatial scales. A person returning home walks along a neighborhood street, enters an apartment building, takes the elevator upstairs, and follows a shared corridor to their door. Once inside, they set their keys on a table. To simulate these activities, we need a continuous route from street to home and objects that respond to physical contact (Figure~\ref{fig:teaser}).

Recent generators can lay out streets and buildings~\cite{Deng2024citycraft,Huang2025majutsucity} and furnish rooms with objects chosen for their intended use~\cite{Yang2024holodeck,Pfaff2026scenesmith}. HoloWorld~\cite{Huang2026world} fits interiors to building footprints, and MANSION~\cite{Che2026mansion} coordinates layouts across floors. Connecting these environments requires information that is easy to lose when generating each part separately. A building footprint specifies where the walls meet the ground, yet it leaves open where a walkway should meet the entrance. Inside an apartment, a cabinet can block the only approach to a table even when the two pieces of furniture never touch.

We introduce \textbf{CommunityWeaver}, a hierarchical framework that generates furnished residential communities from a road layout and building requirements. At every scale, we place each assembly according to how it connects to its surroundings and move its parts together to preserve their spatial relationships.

For example, the building planner aligns each apartment door with a shared corridor by translating, rotating, or mirroring the entire apartment plan. The rooms and their openings retain their relative positions. Corridors lead to stairs and elevators that connect the residential floors to the ground floor. The site planner can then position the building and route a pedestrian path to its entrance using the door's location, orientation, and elevation.

Within an apartment, functional groups guide object selection, while physical support determines which objects move together during a repair. A desk and chair form a functional group because the seat height must suit the work surface. If the desk blocks a passage, the planner can move it with the lamp it supports while leaving the chair in place. Visual inspection, physical simulation, and accessibility checks guide these repairs.

Among the five generators we evaluate, CommunityWeaver achieves the highest mean scores for room completeness, image quality (Q-Align), and whole-home aesthetics. After one second of simulation, an average of 98.89\% of objects per room remain stable. Navigation reveals a gap between individual skills and their use in sequence. Five vision-language agents complete 57 of 100 standalone trials but only one of 100 long-horizon episodes from the street to a target object.

Our main contributions are as follows.
\begin{itemize}
    \item We generate connected communities by assembling complete apartment plans around shared corridors and linking floors through stairs and elevators. During site placement, we transform each entrance with its building so that pedestrian paths meet the actual doorway.
    \item We combine visual reasoning with mesh measurements to identify how each asset is supported, which surfaces can support other objects, and how much clearance each surface offers. These annotations guide selection and placement across an expandable library of over 30,000 simulation-ready assets.
    \item We assess scene quality, physical stability, and accessibility through comparisons and ablations. We pair four standalone navigation tasks with a continuous task to identify which stages limit end-to-end success.
\end{itemize}

\begin{figure*}[!t]
\centering
\includegraphics[width=\textwidth]{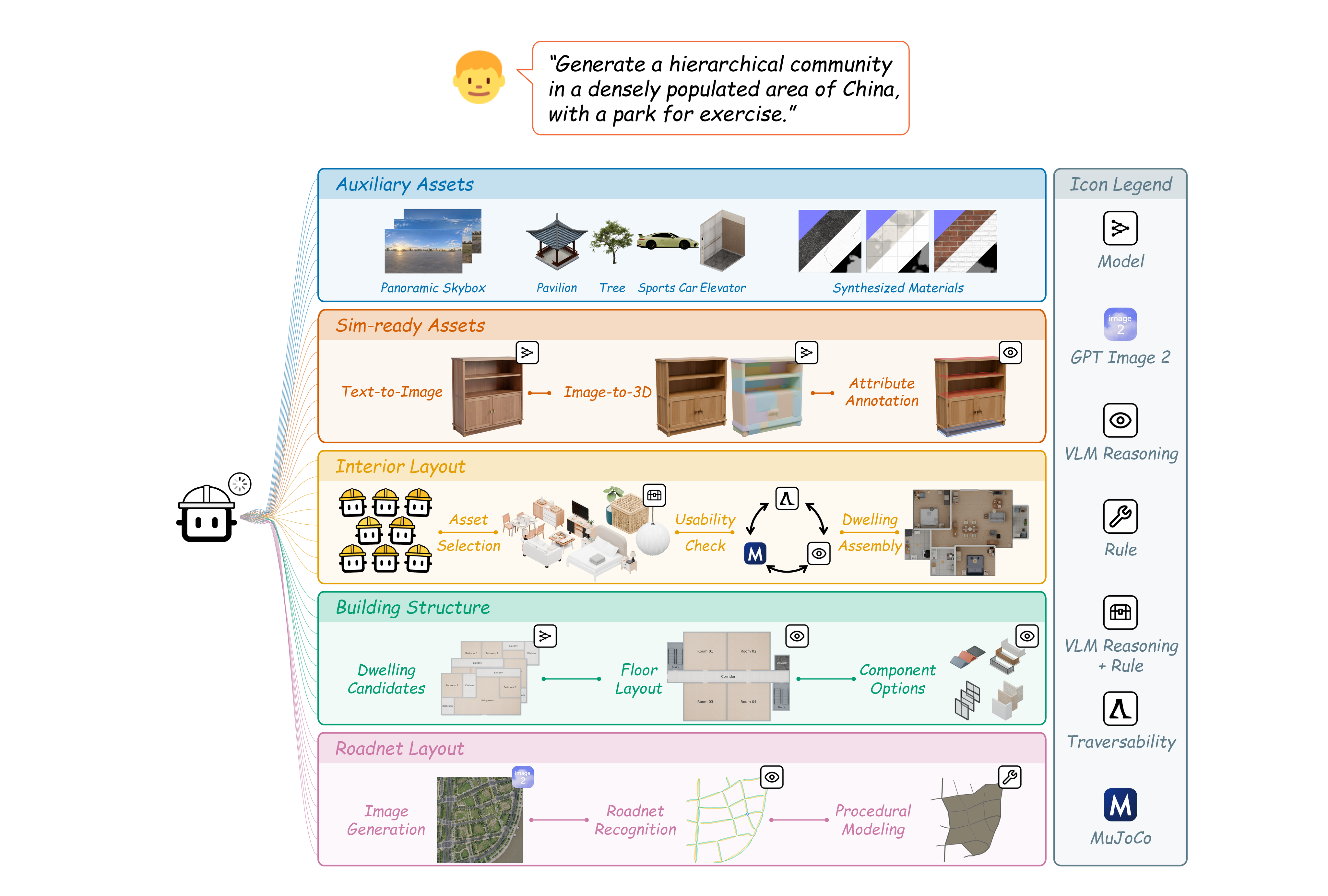}
\caption{\textbf{Overview of CommunityWeaver.} A community request coordinates road-network modeling, building structure, interior layout, simulation-ready asset generation, material synthesis, and auxiliary assets. Road and dwelling geometry organize the architectural hierarchy, while asset selection and annotation support furnishing. Interior layouts are refined through visual reasoning, traversability checks, and MuJoCo simulation before dwelling assembly. The legend identifies the models and rule-based components used at each stage.}
\label{fig:method}
\end{figure*}

\section{Related Work}
\label{sec:related}
\paragraph{From streets to apartments.}
Early procedural models generated street networks and lots, then used grammars to construct buildings~\cite{Parish2001cities,Muller2006buildings}. Recent systems synthesize urban appearance at scale~\cite{Xie2024citydreamer,Lu2026yocity,Wang2026urbanworld} or use language to guide block layouts, building design, and asset selection~\cite{Deng2024citycraft,Zhang2024cityx,Huang2025majutsucity,Liu2026citygenagent}. At the scale of a home, room requirements and adjacency graphs guide floor-plan generation~\cite{Merrell2010residential,Hu2020graph2plan,Nauata2020housegan,Wang2026directly}. HoloWorld~\cite{Huang2026world} fits single-floor interiors to individual building footprints. MANSION~\cite{Che2026mansion} aligns stairs and elevators across floors and loads the destination floor when an agent takes the elevator. CommunityWeaver connects apartment doors to shared corridors, stairs, and moving elevators in one scene. The site planner uses the resulting entrance position, orientation, and elevation to connect each building to a pedestrian path.

\paragraph{Indoor scene composition.}
Indoor scene generators learn distributions over object layouts~\cite{Paschalidou2021atiss,Tang2024diffuscene}, encode placement constraints in procedural rules~\cite{Deitke2022procthor,Raistrick2024indoors}, or use language-guided agents to select and arrange objects~\cite{Yang2024holodeck,Yang2025sceneweaver,Kang2026simworld}. Functional groups and spatial motifs capture recurring arrangements~\cite{Min2024funcscene,Pun2026hsm}. Pair2Scene~\cite{Ran2026pair2scene} learns both functional and support relations. These relations serve different purposes in CommunityWeaver. Function determines which objects the agent selects together. Support determines which objects must move together during a repair, a principle also used to transport stacks in robotic rearrangement~\cite{Barghi2026dynamic}.

\paragraph{Simulation-ready assets and layouts.}
Recent generators equip 3D assets with physical properties and collision geometry~\cite{Wang2025embodiedgen,Cao2026physx,Wang2026embodiedgen}. Placement methods account for clearance and reachability~\cite{Merrell2011furniture,Yang2024physcene}, while scene generation agents use visual inspection and physical simulation to refine layouts~\cite{Pfaff2026scenesmith,Xia2026sage}. CommunityWeaver links asset selection to these checks. It measures the usable area and clearance of each support surface to determine what fits, then checks whether an agent can reach the intended objects from the apartment entrance.

\paragraph{Navigation across spatial scales.}
Prior work studies urban mobility and cross-floor object search~\cite{Wu2025metaurban,Li2026lifelong}. BridgeNav~\cite{Zhao2026bridgenav} evaluates entry from outdoors, while NavVerse~\cite{Wu2026navverse} tests travel from buildings into outdoor spaces. Our routes continue from the street through the entrance to a specified apartment on another floor. Requiring a stop inside the target room distinguishes reaching the object from approaching it through a wall or from a different floor.

\section{CommunityWeaver}
\label{sec:method}
\label{sec:hierarchy}
The top-level agent turns a community request into briefs for the road network and environment, building structure, and individual homes (Figure~\ref{fig:method} and Appendix~\ref{sec:prompt-decomposition}). Each stage passes the geometry needed by the next. The street graph bounds buildable blocks. Buildings expose their envelopes and entrance poses. Each floor connects apartments to shared circulation and vertical cores, and each room records its boundary, doors, windows, and installed objects.

Let $T_{\mathrm{site},b}$, $T_{b,f}$, $T_{f,u}$, and $T_{u,a}$ place building $b$ on the site, floor $f$ in the building, unit $u$ on the floor, and asset $a$ in the unit, respectively. The asset's world transform is
\begin{equation}
T_{\mathrm{world},a}
= T_{\mathrm{site},b} T_{b,f} T_{f,u} T_{u,a}.
\label{eq:transform}
\end{equation}
After fixing the unit scale, we apply the same placement transform, including any reflection, to its furniture and openings. A mirrored apartment thus retains the alignment between its doors and the spaces left clear for access.

\begin{figure*}[!t]
    \centering
    \includegraphics[width=0.85\textwidth]{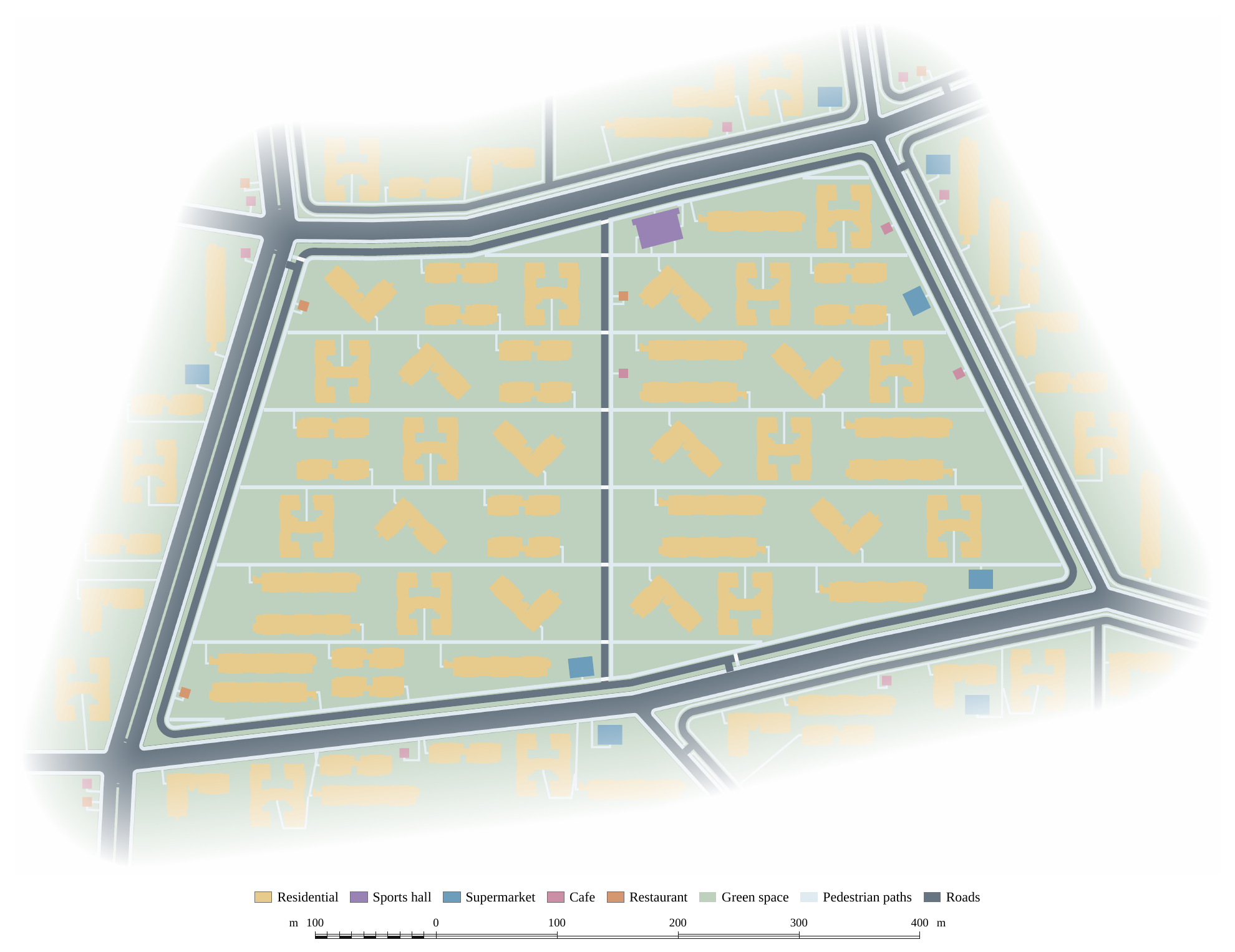}
    \caption{\textbf{Block layout and surrounding streets.} The agent places buildings and paths with geometric tools. Colors distinguish residences, sports halls, supermarkets, cafes, restaurants, green spaces, pedestrian paths, and roads.}
    \label{fig:community-block-layouts}
\end{figure*}

\subsection{From Streets to Connected Buildings}
\label{sec:structure}
\paragraph{Roads and blocks.}
GPT-Image-2~\cite{OpenAIImage2026} renders the terrain and roads from the road brief, leaving out buildings. A vision-language agent traces centerlines and intersections and infers travel directions and cross sections. We convert this graph into metric roads and block polygons. Optional junction spacing adjusts distances while preserving the validated topology, making room for buildings and circulation (Appendix~\ref{sec:road-generation}).

\paragraph{Apartment-first architecture.}
Given the building type, story count, and units per floor, the agent specifies a room program and samples apartment plans with CE2EPlan~\cite{Wang2026directly}. We translate, reflect, and rotate whole apartments in multiples of $90^\circ$ so that room polygons remain intact. Shared corridors connect apartment doors to stairs, elevators, and the ground-floor entrance. Repeated floors share geometry and retain distinct identities (Appendix~\ref{sec:residential-buildings}).

\paragraph{Entrance-aware site placement.}
To connect a building to a pedestrian path, the site planner needs the entrance position, outward normal, and elevation in site coordinates. It transforms these with the footprint as it places and centers buildings subject to setbacks, inter-building gaps, and circulation clearances. A walkway then links each entrance step to the block's pedestrian network (Figure~\ref{fig:community-block-layouts}).

\subsection{Asset Generation and Annotation}
\label{sec:asset_supply}
The furnishing agent requests objects by function and appearance. The same system supplies auxiliary assets, while procedural tools construct components whose dimensions depend on the site or building (Appendix~\ref{sec:other-assets}).

\paragraph{Household asset retrieval and generation.}
Qwen3-Embedding-0.6B~\cite{Zhang2025qwen} matches descriptions to a library of over 30,000 assets. We use the same pipeline to build the library and fill gaps on demand. FLUX.2 Klein 4B~\cite{BFLKlein2026} produces candidate images, and TRELLIS.2~\cite{xiang2025trellis2} reconstructs a textured mesh from the selected view. We simplify the visual mesh, bake its textures, and use CuACD~\cite{Shi2026cuacd} convex decomposition to build collision proxies. Each new asset enters the library after annotation (Appendix~\ref{sec:asset-generation}).

\begin{figure*}[!t]
\centering
\includegraphics[width=\textwidth]{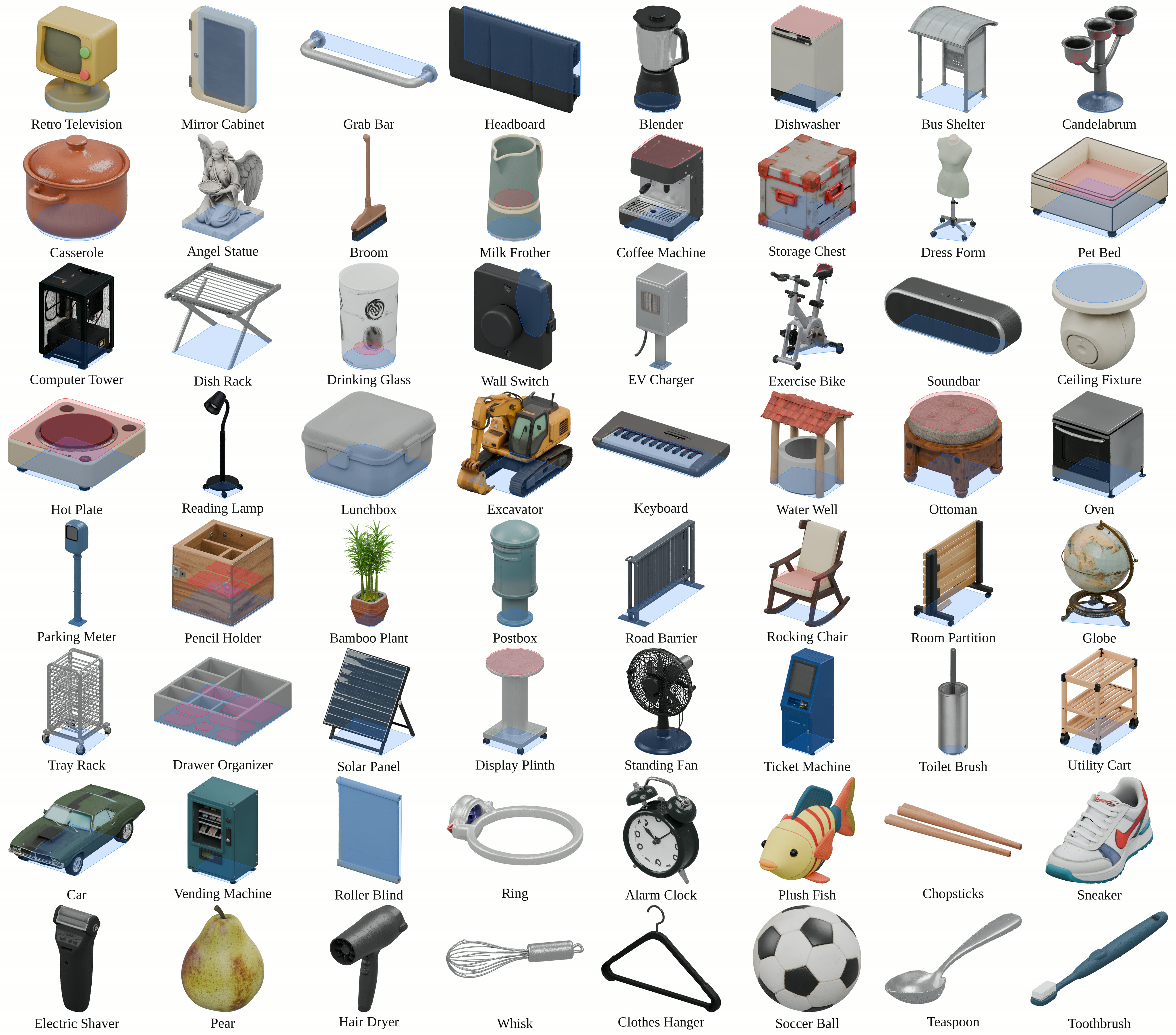}
\caption{\textbf{Support interfaces across 64 asset categories.} Red marks surfaces that can carry other objects. Blue marks contacts with a supporting object or mounting surface. The gallery also includes examples without contact or support annotations.}
\label{fig:assets}
\label{fig:additional-asset-gallery}
\end{figure*}

\paragraph{Geometry and support annotations.}
A vision-language agent estimates orientation, metric scale, physical parameters, and support type from rendered views. Geometric tools find candidate contacts along the inferred directions. The agent selects regions according to function. A chair, for example, can support an object on its seat and receive support through its feet. We measure clearance above each supporting region to determine what fits there (Figure~\ref{fig:assets}).

\paragraph{Material synthesis.}
For roads, sidewalks, walls, floors, and tiles (Figure~\ref{fig:method}), GPT-Image-2~\cite{OpenAIImage2026} generates base colors and Stable Diffusion XL (SDXL)~\cite{Podell2024sdxl} repairs seams. PBRify\_Remix~\cite{KimPBRify} estimates normal, roughness, and relative height maps. We derive ambient occlusion (AO) from height and use Material Maker~\cite{MaterialMaker} to add cracks, dirt, and water stains across material channels (Appendix~\ref{sec:material-generation}).

\paragraph{Procedural geometry.}
Procedural content generation (PCG) turns the floor plans in Sec.~\ref{sec:structure} into building shells and sets the number of elevator buttons to match the story count.

\subsection{Indoor Layout Generation and Refinement}
\label{sec:assembly}
\label{sec:feedback}
Two relationships guide layout. Functional groups specify which objects to arrange together. Support chains specify which objects must move together during repair.

\paragraph{Plan functional groups.}
The agent describes each group and standalone object for retrieval or generation. A dining table and its chairs form a group because their relative positions determine whether people can use them together. The plan leaves exact dimensions and contacts to assembly.

\paragraph{Assemble and place objects.}
A local agent selects group members jointly from visual cards and the annotations in Sec.~\ref{sec:asset_supply}. Each asset receives one isotropic scale for its geometry, contact regions, and clearances. The agent places or mounts objects in support order, from floor-standing furniture to items stacked on it. The room agent then positions complete groups and standalone objects.

\paragraph{Check and refine the layout.}
MuJoCo~\cite{Todorov2012mujoco} simulates movable objects. We check collisions, support, and installation, inspect group and room views, and test for collision-free paths from the unit entrance to functional targets. If a table blocks a path, for example, we can move the table and its contents together while leaving the chairs in place. We recheck the revised layout (Appendix~\ref{sec:interior-layout}).

\subsection{Community Instantiation and Export}
Across communities, the average scale exceeds 35,000 apartment instances and 300 buildings. The community reported here contains 309 buildings. To support real-time rendering, we reuse 20 furnished layouts per community. We check room polygons for compatibility before applying Eq.~\ref{eq:transform}. Each apartment and object keeps its own identity and pose for task annotation, while repeated instances share mesh and material data.

The Blender~\cite{BlenderSoftware} export preserves architectural geometry and object transforms. Unreal Engine~\cite{EpicUnreal2026} streams nearby content and supports pedestrian motion, door operation, and elevator travel. Appendices~\ref{sec:sky-environment} and~\ref{sec:scene-assembly} describe lighting, streaming, and interaction.

\begin{figure*}[!t]
    \centering
    \includegraphics[width=\linewidth]{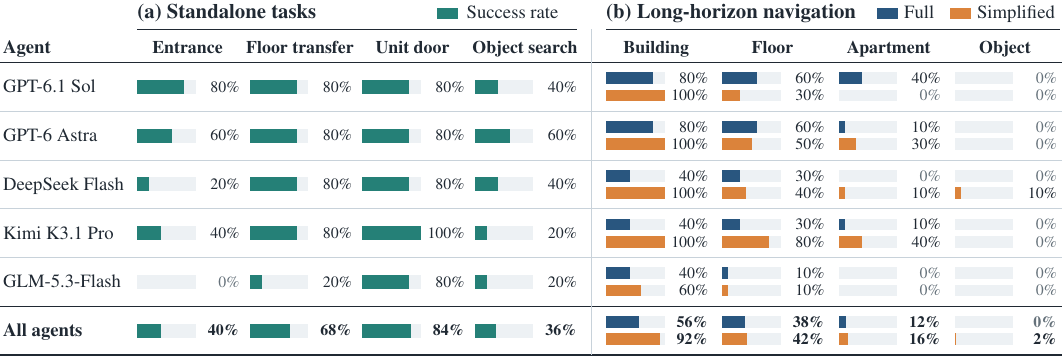}
\caption{\textbf{Isolated skills and continuous navigation.} (a) Success rate over five trials per agent and task. (b) Share of ten routes per agent reaching each stage under Full (top) and Simplified (bottom) interactions. The denominator stays fixed across stages. \emph{Object} records an approach within 2\,m horizontally in the target room. Task completion additionally requires an explicit stop there.}

    \label{fig:nav-progress}
\end{figure*}

\section{Experiments}
\label{sec:exp}
We evaluate navigation through the community (Sec.~\ref{sec:navigation}), the quality of furnished homes (Sec.~\ref{sec:scene-evaluation}), and the effects of individual layout components (Sec.~\ref{sec:ablation}).

\paragraph{Navigation tasks.}
Four standalone tasks isolate building-entrance search, floor transfer, unit-door search, and indoor object search. The long-horizon task starts outdoors. The agent must enter the building, take the stairs or elevator to the specified floor, locate the apartment, and find a target object in a designated room. Unfinished trials fail when they exhaust their budget. Standalone trials default to 30 minutes of wall-clock time. Long-horizon episodes end after 320 actions or 900\,s of simulated action time, whichever comes first.

\subsection{Embodied Navigation}
\label{sec:navigation}
We test GPT-6.1 Sol~\cite{OpenAISol2026}, GPT-6 Astra~\cite{OpenAIAstra2026}, DeepSeek-V4.1-Flash-1017~\cite{DeepSeekFlash2026}, Kimi K3.1 Pro~\cite{MoonshotKimi2026}, and GLM-5.3-Flash~\cite{ZaiFlash2026}. Agents receive first-person views and a text instruction. Appendix~\ref{sec:navigation-protocol} gives the evaluation protocol.

\subsubsection{Standalone Navigation Tasks}
\label{sec:nav-standalone}
Each agent repeats each task five times from a fixed start. Starting in a corridor, for example, isolates the ability to find an apartment door from the ability to reach that floor.

\paragraph{Overall performance.}
Agents completed 57 of 100 trials (Figure~\ref{fig:nav-progress}a). They found the unit door in 84\% of trials and reached the requested floor in 68\%. Finding the building entrance (40\%) and locating an object indoors (36\%) proved harder.

\paragraph{Agent differences.}
GPT-6.1 Sol and GPT-6 Astra each completed 14 of 20 trials. Sol led on entrance search (4/5) and Astra on object search (3/5). Kimi found the door in all five trials but the object in only one. GLM found the unit door four times and missed the building entrance in all five trials. DeepSeek and Kimi each completed four floor transfers, with mean successful times of 317.7 and 1,081.3\,s, respectively (Table~\ref{tab:nav-efficiency}).

\paragraph{Failure patterns.}
Timeouts accounted for 36 of 43 failures, including 14 of 15 failed entrance searches. In 15 of 16 failed object searches, agents came within 1.5\,m of the object horizontally from a living or dining area. All 16 trajectories stayed outside the target room. A distance check alone would miss this distinction.

\subsubsection{Long-Horizon Navigation}
\label{sec:nav-long}
We next ask where progress breaks down when agents must combine these skills without a reset. Each agent attempts the same ten routes twice. \emph{Full} requires operating doors and riding a moving elevator or walking up stairs, with mesh collisions for furniture. \emph{Simplified} automates building entry, holds interior doors open, transfers the agent to the selected floor, and uses furniture bounding boxes. Both conditions preserve the indoor--outdoor route.

\paragraph{Progress along the route.}
Across 100 episodes, agents entered the building in 74, reached the target floor in 40, entered the specified apartment in 14, and entered the target room in two (Figure~\ref{fig:nav-progress}b). DeepSeek completed one Simplified episode by stopping within 2\,m of the object inside that room. Appendices~\ref{sec:long-protocol} and~\ref{sec:route-diagnostics} describe the scoring criteria and paired route comparisons.

\paragraph{Agent differences.}
All five agents entered the building more often under Simplified. The aggregate entry rate rose from 56\% to 92\%, while floor arrival rose from 38\% to 42\% and target-apartment entry from 12\% to 16\%. Sol entered the correct apartment on four Full routes and none under Simplified. Kimi went from one to four. No agent entered the correct apartment on the same route in both conditions.

\paragraph{Why spatial detail matters.}
In 18 of 22 failed Full entries, the agent came within 2\,m of the entrance. Door geometry distinguishes approaching the building from crossing its threshold. Inside, seven trajectories passed within 2\,m of the object in plan view, but only one did so in the correct room. Floor, apartment, and room boundaries expose apparent arrivals from other spaces. Because the conditions change several interactions together, these observations identify where navigation fails without isolating the effect of any single change.

\subsection{Scene Evaluation}
\label{sec:scene-evaluation}
\subsubsection{Visual Quality and Completeness}
\label{sec:quality}
\label{sec:setup}

\begin{figure}[!t]
\centering
\includegraphics[width=\linewidth]{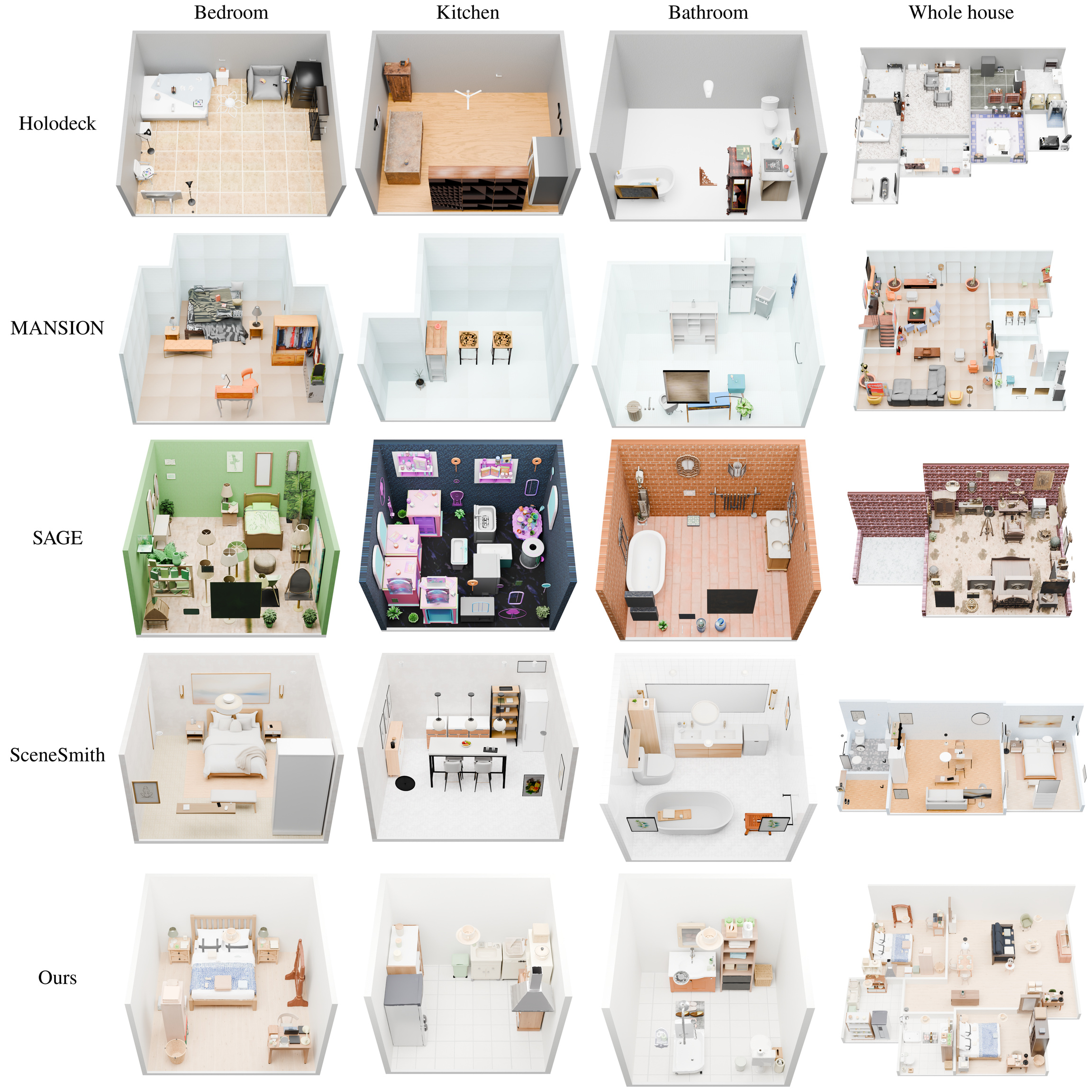}
\caption{Rows show Holodeck, MANSION, SAGE, SceneSmith, and CommunityWeaver (Ours). Columns show bedrooms, kitchens, bathrooms, and entire homes.}

\label{fig:qualitative}
\end{figure}

\paragraph{Collections and baselines.}
Our 20 homes span four plans and five styles (modern minimal, Scandinavian natural, Japanese wood, midcentury retro, and cream modern). Excluding balconies gives 100 rooms, with 40 bedrooms and 20 each of living rooms, kitchens, and bathrooms. We compare retained outputs from Holodeck~\cite{Yang2024holodeck}, MANSION~\cite{Che2026mansion}, SAGE~\cite{Xia2026sage}, and SceneSmith~\cite{Pfaff2026scenesmith}. Figure~\ref{fig:qualitative} shows matched examples. Coverage varies by metric.

\paragraph{Visual scoring.}
We render all methods under identical conditions in Blender~\cite{BlenderSoftware}. Q-Align~\cite{Wu2024qalign} measures image quality. GPT-6.1 Sol~\cite{OpenAISol2026} evaluates expected furnishings for each room type (Completeness, adapted from SceneWeaver~\cite{Yang2025sceneweaver}), style and visual consistency (SVC, based on MajutsuCity~\cite{Huang2025majutsucity}), and whole-home aesthetics (LAES, based on SimWorld Studio~\cite{Kang2026simworld}). Appendix~\ref{sec:rendering-protocol} specifies views, prompts, and aggregation.

\paragraph{Visual quality and functional completeness.}
\begin{table}[!t]
\centering
\scriptsize
\setlength{\tabcolsep}{1pt}
\begin{tabular*}{\columnwidth}{@{\extracolsep{\fill}}ccccc@{}}
\toprule
Method & Q-Align $\uparrow$ & Completeness $\uparrow$ & SVC $\uparrow$ & LAES $\uparrow$\\
\midrule
Holodeck & $4.23\pm0.20$ & $5.55\pm1.86$ & $6.72\pm1.18$ & $4.90\pm0.55$\\
MANSION & $4.18\pm0.17$ & $6.37\pm1.80$ & $6.90\pm0.94$ & $4.55\pm0.51$\\
SAGE & $4.12\pm0.31$ & $7.94\pm1.29$ & $7.05\pm1.08$ & $3.90\pm1.20$\\
SceneSmith & $4.30\pm0.13$ & $8.27\pm1.29$ & $\mathbf{9.17\pm0.59}$ & $6.70\pm0.57$\\
Ours & $\mathbf{4.40\pm0.14}$ & $\mathbf{8.65\pm0.78}$ & $8.70\pm0.58$ & $\mathbf{7.00\pm0.00}$\\
\midrule
Real images (reference) & $4.61\pm0.24$ & $8.91\pm1.22$ & $9.63\pm0.65$ & $7.63\pm0.75$\\
\bottomrule
\end{tabular*}
\caption{\textbf{Visual quality of rooms and homes.} Q-Align ranges from 1 to 5, Completeness and LAES from 0 to 10, and SVC from 1 to 10. The photographic reference uses different viewpoints.}

\label{tab:quality}
\label{tab:real-world-gpt-check}
\end{table}

CommunityWeaver ranks first among the five generators on three mean scores (Table~\ref{tab:quality}). Relative to SceneSmith, it scores 8.65 versus 8.27 on Completeness, 4.40 versus 4.30 on Q-Align, and 7.00 versus 6.70 on LAES. SceneSmith leads on SVC (9.17 versus 8.70). A room can contain more of its expected furnishings while showing less consistency in their appearance.

\paragraph{Photographic reference.}
We also score 100 real samples from Matterport3D~\cite{Chang2017matterport} and Poly Haven~\cite{PolyHaven} with the same models. Each sample shows four horizontal views from one position. Differences in viewpoint and the lack of independent human calibration limit this row to a check on how the scorers respond to photographs.

\subsubsection{Physical Plausibility}
\label{sec:geometry}
For the collections in Sec.~\ref{sec:setup}, we measure placement, contact geometry, and stability. Appendix~\ref{sec:physical-estimators} details sample coverage and estimators.

\paragraph{Out-of-bounds placement.}
The SceneEval~\cite{Tam2026sceneeval} downward-ray test finds no out-of-bounds (OOB) placements for CommunityWeaver, SceneSmith, or SAGE. The rates for Holodeck and MANSION are 2.99\% and 4.20\%, respectively.

\begin{table}[!t]
\centering
\scriptsize
\setlength{\tabcolsep}{1pt}
\begin{tabular*}{\columnwidth}{@{\extracolsep{\fill}}ccccc@{}}
\toprule
Method & OOB & Stability & Collision & Separation\\
 & (\%) $\downarrow$ & (\%) $\uparrow$ & (\%) $\downarrow$ & (\%) $\downarrow$\\
\midrule
Holodeck & 2.99 & $68.79\pm15.65$ & $16.75\pm11.02$ & $62.95\pm16.45$\\
MANSION & 4.20 & $64.94\pm21.99$ & $8.79\pm12.67$ & $79.86\pm12.40$\\
SAGE & \textbf{0.00} & $95.06\pm4.65$ & $1.18\pm2.67$ & $97.06\pm4.29$\\
SceneSmith & \textbf{0.00} & $93.85\pm8.80$ & $1.50\pm3.65$ & $1.01\pm3.20$\\
Ours & \textbf{0.00} & $\mathbf{98.89\pm2.51}$ & $\mathbf{0.00\pm0.00}$ & $\mathbf{0.02\pm0.20}$\\
\bottomrule
\end{tabular*}
\caption{\textbf{Placement, stability, and contact geometry.} OOB uses visual meshes. Collision counts assets with penetration $d>1$\,mm. Separation counts directed support pairs with gaps above the same threshold. Static distances use collision meshes for Ours and SceneSmith and visual meshes for the other methods.}

\label{tab:physics}
\end{table}

\paragraph{Penetration and support separation.}
CommunityWeaver records 0.00\% collision and 0.02\% separation at 1\,mm (Table~\ref{tab:physics}). SAGE has 1.18\% collision yet 97.06\% separation. Even small gaps can exceed the threshold. Collision proxies, support annotations, and exports vary, so the comparison with SceneSmith cannot isolate the effect of MuJoCo~\cite{Todorov2012mujoco} versus Drake~\cite{Tedrake2019drake}.

\paragraph{Dynamic stability.}
We apply the REST3D~\cite{Ma2026rest3d} stability criterion in Isaac Sim~5.1~\cite{NVIDIAIsaacSim}. After one second, 98.89\% of objects remain stable on average across CommunityWeaver rooms, compared with 95.06\% for SAGE and 93.85\% for SceneSmith. Colliders and physical properties still vary by method.

\subsubsection{Geometric Accessibility}\label{sec:accessibility}
Connectedness measures the share of navigable area in the largest connected component. Asset reachability measures the fraction of floor-standing assets adjacent to it. Holodeck leads on both measures, while CommunityWeaver scores 88.30\% and 81.20\%, respectively (Table~\ref{tab:accessibility}).

\par\medskip
\noindent\begin{minipage}{\columnwidth}
\centering
\scriptsize
\setlength{\tabcolsep}{1.5pt}
\begin{tabular*}{\columnwidth}{@{\extracolsep{\fill}}cccc@{}}
\toprule
Method & Connectedness (\%) $\uparrow$ & Reachability (\%) $\uparrow$ & Geo. mean (0--100) $\uparrow$\\
\midrule
Holodeck & $\mathbf{98.79\pm4.21}$ & $\mathbf{89.00\pm13.56}$ & $54.38\pm8.78$\\
MANSION & $89.07\pm14.26$ & $87.41\pm16.51$ & $60.43\pm10.23$\\
SAGE & $78.56\pm21.42$ & $47.89\pm20.49$ & $53.17\pm8.14$\\
SceneSmith & $89.09\pm14.91$ & $85.85\pm15.29$ & $59.01\pm7.31$\\
Ours & $88.30\pm15.25$ & $81.20\pm17.96$ & $\mathbf{65.26\pm7.73}$\\
\bottomrule
\end{tabular*}
\captionof{table}{\textbf{Geometric accessibility.} The last column combines furnishing density and asset reachability within each room.}

\label{tab:accessibility}
\end{minipage}\par

\medskip
\noindent\begin{minipage}{\columnwidth}
\centering
\small
\setlength{\tabcolsep}{3pt}
\begin{tabular*}{\columnwidth}{@{\extracolsep{\fill}}ccc@{}}
\toprule
Method & Assets/m$^2$ $\uparrow$ & Time (min) $\downarrow$\\
\midrule
Holodeck & 1.17 & \textbf{3.00}\\
MANSION & 0.90 & \textbf{23.25}\\
SAGE & \textbf{3.08} & 235.13\\
SceneSmith & 1.75 & 174.34\\
Ours & 2.91 & 28.43\\
\bottomrule
\end{tabular*}
\captionof{table}{\textbf{Asset richness and generation time.} ScIntBench~\cite{Ying2026scintbench} reports minutes per room for Holodeck, SAGE, and SceneSmith. MANSION and Ours use estimates per home.}

\label{tab:cost-richness}
\end{minipage}\par

Sparse furnishing leaves fewer obstacles. To account for this effect, we combine a density proxy and asset reachability using their geometric mean within each room (Appendix~\ref{sec:accessibility-protocol}). CommunityWeaver leads on this composite score ($65.26\pm7.73$), compared with $54.38\pm8.78$ for Holodeck. The composite rewards access in densely furnished rooms.

\subsubsection{Generation Cost and Asset Richness}
\label{sec:cost-richness}

CommunityWeaver averages 2.91 distinct source assets per square meter, above Holodeck, MANSION, and SceneSmith and below SAGE (3.08). Its estimated generation time is 28.43 minutes per furnished home (Table~\ref{tab:cost-richness}). Holodeck has the shortest reported time per room (3.00 minutes) and MANSION the shorter estimate per home (23.25 minutes). We compare times only within each unit.

\subsection{Component Ablations}
\label{sec:ablation}
We hold the $8\times12$\,m plan and modern-minimal furnishing brief fixed. Starting from the Full pipeline, we remove functional groups, support annotations, the physical toolkit, or accessibility feedback one at a time. We measure collision, floating, stability, asset reachability, and LAES. Each removal contributes four independent runs covering 20 rooms. Table~\ref{tab:ablation} compares each removal with Full on this plan and style, separately from the collection-level results. Appendix~\ref{sec:component-ablations} specifies which operations each variant retains.

\begin{strip}
\noindent\begin{minipage}{\textwidth}
\centering
\small
\setlength{\tabcolsep}{4pt}
\begin{tabular*}{\linewidth}{@{\extracolsep{\fill}}cccccc@{}}
\toprule
Variant & Collision $\downarrow$ & Floating $\downarrow$ & Stability $\uparrow$ & Access $\uparrow$ & LAES $\uparrow$ \\
\midrule
Full & {\boldmath$0.00\pm0.00$} & $0.50\pm1.04$ & $99.11\pm2.03$ & $76.97\pm20.03$ & {\boldmath$7.00\pm0.00$} \\
w/o functional groups & {\boldmath$0.00\pm0.00$} & {\boldmath$0.00\pm0.00$} & {\boldmath$99.27\pm2.15$} & $62.52\pm26.36$ & $6.25\pm0.50$ \\
w/o support annotations & {\boldmath$0.00\pm0.00$} & $0.17\pm0.75$ & $95.08\pm9.19$ & {\boldmath$77.61\pm20.94$} & {\boldmath$7.00\pm0.00$} \\
w/o physical toolkit & $34.64\pm15.82$ & $29.03\pm12.19$ & $80.36\pm14.45$ & $67.59\pm17.28$ & $6.75\pm0.50$ \\
w/o accessibility feedback & {\boldmath$0.00\pm0.00$} & $0.61\pm1.33$ & $97.91\pm3.30$ & $63.14\pm23.70$ & {\boldmath$7.00\pm0.00$} \\
\bottomrule
\end{tabular*}
\captionof{table}{\textbf{Component ablations on the same apartment plan.} Collision, floating, stability, and asset reachability (Access) are percentages. Floating measures support separation. Collision and floating use $d>1$\,mm. LAES ranges from 0 to 10.}
\label{tab:matched-full-control}\label{tab:ablation}
\end{minipage}
\end{strip}

\paragraph{Physical feedback and support geometry.}
Among the five variants, removing the physical toolkit gives the highest collision (34.64\%) and floating (29.03\%) rates and the lowest stability (80.36\%). This removal includes contact queries and repairs alongside settling. Without support annotations, stability drops from 99.11\% to 95.08\% despite less floating (0.17\% versus 0.50\%) and slightly higher access (77.61\% versus 76.97\%). Mean displacement reaches 17.48\,mm, versus less than 1\,mm without groups or accessibility feedback.

\paragraph{Grouping and accessibility.}
Table~\ref{tab:ablation} reports 99.27\% stability without groups, but lower LAES (6.25 versus 7.00) and access (62.52\% versus 76.97\%) than Full. Without accessibility feedback, access is 63.14\% and connectedness is the lowest among the removal variants (81.02\%), despite zero measured collisions and LAES of 7.00. A collision-free arrangement can still block a route to an object.

\par\noindent\begin{minipage}{\columnwidth}
\section{Conclusion}
CommunityWeaver generates residential communities in which a continuous route can lead from a street to an object inside a home. The system places buildings by their entrances, aligns apartments with shared corridors, and preserves support chains during furniture repair. Reusing furnished layouts allowed us to assemble 309 buildings while retaining distinct apartment and object identities. Across five generators, CommunityWeaver achieved the highest mean completeness, Q-Align, and whole-home aesthetic scores. In navigation trials, agents often approached doors without crossing them or came close to objects from adjacent rooms. Explicit geometry at each scale makes these failures visible even when the distance to the target is small.
\end{minipage}\par

\clearpage
{\small\bibliographystyle{ieeenat_fullname}\bibliography{references}}
\clearpage
\appendix
\section{System Architecture and Prompt Decomposition}
\label{sec:prompt-decomposition}

\begin{figure*}[t]
    \centering
    \includegraphics[width=\textwidth]{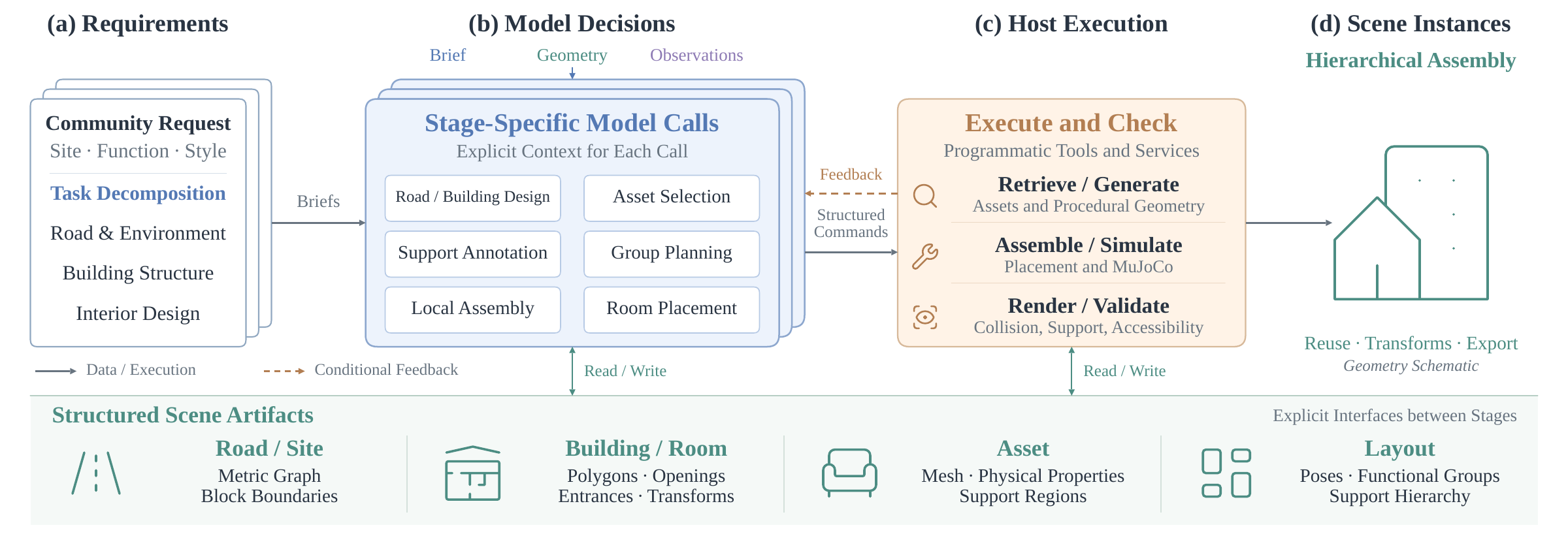}
    \caption{\textbf{From a request to scene instances.} Models turn briefs, geometry, and observations into structured decisions. The host executes them and returns feedback. Scene data link the stages and support hierarchical reuse.}
    \label{fig:system-architecture}
\end{figure*}

\subsection{System Architecture}
\label{sec:system-architecture}

\paragraph{Model decisions and program execution.}
Each model call in Figure~\ref{fig:system-architecture} handles a specific task in Sec.~\ref{sec:method}. Given a brief, upstream geometry, and observations, the model returns a design decision or command. The host schedules retrieval, generation, geometry construction, assembly, simulation, and validation. Table~\ref{tab:system-tools} lists the inputs, operations, and outputs of all eleven tools.

\paragraph{Feedback during assembly.}
For interiors, the model selects assets and issues commands for placement, mounting, rotation, and directional snapping. Visual inspection identifies objects to correct and suggests changes. Simulation and traversability checks return physical states and blocked targets. The model uses these diagnostics and rendered views to propose adjustments, which the host executes and validates (Appendix~\ref{sec:interior-layout}).

\paragraph{Interfaces between stages.}
Road graphs and block boundaries constrain building placement. Building and room polygons, openings, and transforms define usable space. The furnishing stage adds asset geometry, physical attributes, support regions, object poses, functional groups, and support hierarchies. The host composes instances using Eq.~\ref{eq:transform} (Appendix~\ref{sec:scene-assembly}).

\begin{table*}[t]
\centering
\caption{\textbf{Eleven tools used by CommunityWeaver.} Each row traces a command from its inputs to the information returned to the agent.}
\label{tab:system-tools}
\begingroup
\footnotesize
\setlength{\tabcolsep}{3pt}
\renewcommand{\arraystretch}{1.16}
\begin{tabular}{@{}>{\centering\arraybackslash}m{\dimexpr.14\textwidth-1.6\tabcolsep\relax}>{\centering\arraybackslash}m{\dimexpr.17\textwidth-1.6\tabcolsep\relax}>{\centering\arraybackslash}m{\dimexpr.20\textwidth-1.6\tabcolsep\relax}>{\centering\arraybackslash}m{\dimexpr.275\textwidth-1.6\tabcolsep\relax}>{\centering\arraybackslash}m{\dimexpr.215\textwidth-1.6\tabcolsep\relax}@{}}
\toprule
\textbf{Tool} & \textbf{Stage} & \textbf{Input} & \textbf{Execution} & \textbf{Output} \\
\midrule
\textbf{Image Cropping} & Road-image parsing & Source image and crop region & Crop the requested region & Image crop and coordinate mapping \\
\addlinespace[3pt]
\textbf{PCG} & Road and building construction & Design parameters and planar geometry & Construct road surfaces, building shells, and components & 3D geometry and spatial interfaces \\
\addlinespace[3pt]
\textbf{Asset Retrieval} & Initial selection, reselection, and additions & Object description & Encode the description and retrieve the top three candidates & Candidate assets, images, dimensions, and annotations \\
\addlinespace[3pt]
\textbf{Missing-Asset Generation} & After unsuccessful retrieval & Object description and requirements & Generate images, reconstruct assets, annotate, and add to the library & New assets and annotations \\
\addlinespace[3pt]
\textbf{Support Geometry Extraction} & Asset annotation & Mesh, contact roles, and directions & Extract contacts, select supporting regions, and measure clearance & Supporting surfaces, receiving surfaces, and clearance \\
\addlinespace[3pt]
\textbf{Local Placement} & Functional-group assembly, standalone placement, and additions & Instance, parent, position, orientation, and release height & Apply floor, wall, ceiling, support, or free-fall placement & Initial poses and support or mounting relations \\
\addlinespace[3pt]
\textbf{Directional Snapping} & Local assembly and room placement & Source, direction, targets, gap, and support constraints & Translate to just before contact or to the requested gap & Updated pose, travel distance, and contact or obstruction status \\
\addlinespace[3pt]
\textbf{Visual Inspection} & Visual review after layout placement & Group and room views, requirements, and object data & Inspect visible asset-selection, pose, and arrangement issues & Affected objects, reasons, and correction suggestions \\
\addlinespace[3pt]
\textbf{Physical Simulation} & Local assembly, additions, and physical refinement & Poses, collision geometry, and physical parameters & Simulate settling and contact with mounted objects fixed & Simulated poses and status report \\
\addlinespace[3pt]
\textbf{Traversability Checking} & After room placement and accessibility repairs & Architecture, layout, entrance, and functional targets & Check reachability from the entrance to each functional target & Pass or fail, blocked targets, and connectivity \\
\addlinespace[3pt]
\textbf{Building-Group Centering} & Building-group arrangement and site placement & Strip, building envelopes, gap and boundary constraints & Align building centers and balance gaps and end margins & Translations, spacing, and feasibility status \\
\bottomrule
\end{tabular}
\endgroup
\end{table*}

\subsection{User Prompt Decomposition}

The top-level agent keeps explicit user constraints, fills in unspecified details, and carries shared style and scene requirements into six briefs.

\begin{itemize}
    \item \textbf{Road network.} Road organization and spatial characteristics for a top-down image without buildings.
    \item \textbf{Sky and lighting.} Sky appearance and environment-lighting settings.
    \item \textbf{Materials.} Surface types, colors, textures, and procedural variations.
    \item \textbf{Residential buildings.} Building type, units per floor, and story count for each design.
    \item \textbf{Furnishing.} Interior style, functions, intended use, and constraints for homes and other buildings.
    \item \textbf{Other buildings and outdoor assets.} Types, uses, and appearance for retrieval or generation.
\end{itemize}

\section{Road Network Generation}
\label{sec:road-generation}

The road stage in Sec.~\ref{sec:structure} takes 5.50 minutes on average. The resulting blocks have a mean area of 181,094.60~m$^2$.

\paragraph{Road representation and attribute estimation.}
Nodes represent intersections, roundabouts, boundary exits, and dead ends. Each edge stores a centerline polyline, travel direction, motorized lane counts by direction, cycle lanes, and planted separators. The model inspects the full image and requests local crops as needed. It omits roads with uncertain directions or motorized lane counts and removes nodes left isolated. A user-specified scale takes precedence.

\paragraph{Structural validation and visual correction.}
We check identifier uniqueness, node references, centerline endpoints, duplicate roads, isolated nodes, self-intersections, and unmodeled crossings. Once the graph passes, the model inspects a centerline and node overlay on the input image. It checks road alignment, junctions, bends, and boundary connections. Each correction triggers another structural check.

\paragraph{Short-road merging and metric layout adjustment.}
For each road with total centerline length below 40~m, we attempt to merge its endpoints at their midpoint, remove the edge, and update adjacent roads. We reject merges involving roundabouts or causing self-loops, attribute conflicts, or invalid crossings. The graph must pass validation before we commit a merge.

For each continuous road between adjacent junctions, the agent selects a target centerline length within a range such as 400--500~m. Numerical optimization adjusts node positions to meet the range while minimizing changes to the reference layout and road directions. We remap each polyline to its new endpoints.

\paragraph{Road-surface construction.}
We buffer centerlines according to road cross sections, then use unions and differences to join roadways at intersections and separate cycle lanes, planted strips, and roundabouts. Sidewalks follow the merged road region. We triangulate these regions to produce meshes.

\paragraph{City-block extraction.}
We find closed loops of road centerlines without using the image border to close them. We subtract roadways, sidewalks, cycle lanes, separators, and traffic islands and discard boundary-touching regions and those below 1~m$^2$. The remaining polygons preserve interior holes. We check them for overlap with roads and with each other.

\section{Sky Panorama and Environment Lighting}
\label{sec:sky-environment}

\begin{figure*}[t]
\centering
\begin{minipage}[t]{0.24\textwidth}
\centering
\includegraphics[width=\linewidth]{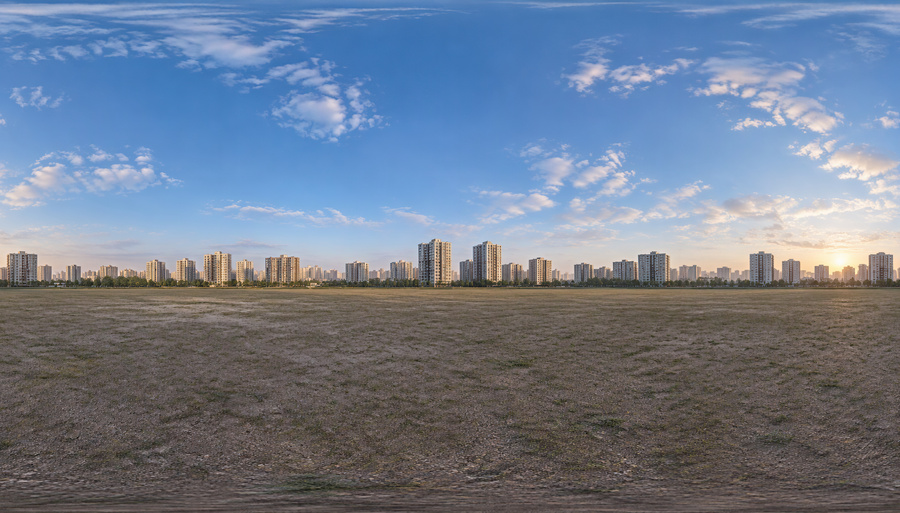}
{\small (a) Sky environment 1\par}
\end{minipage}\hfill
\begin{minipage}[t]{0.24\textwidth}
\centering
\includegraphics[width=\linewidth]{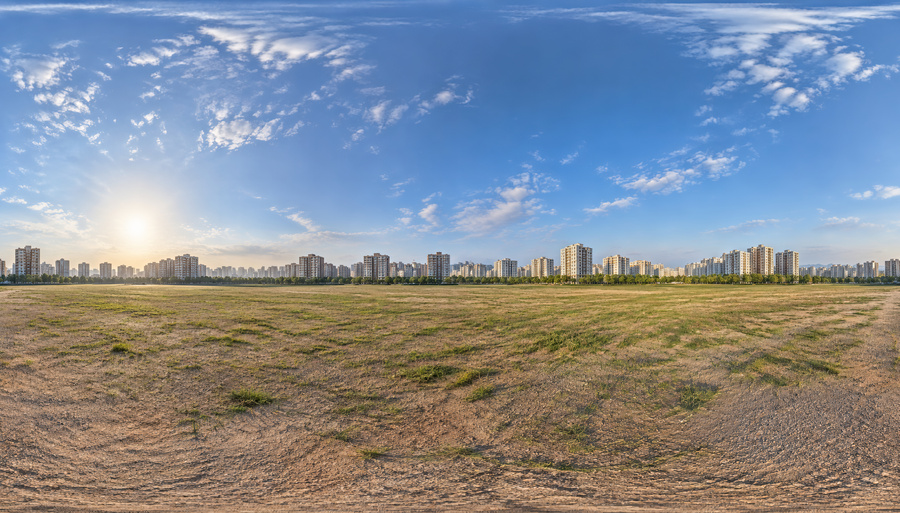}
{\small (b) Sky environment 2\par}
\end{minipage}\hfill
\begin{minipage}[t]{0.24\textwidth}
\centering
\includegraphics[width=\linewidth]{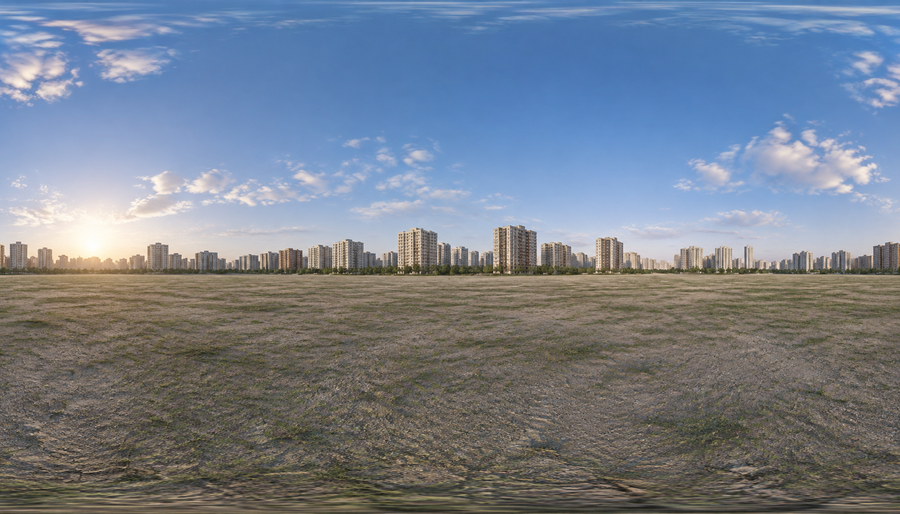}
{\small (c) Sky environment 3\par}
\end{minipage}\hfill
\begin{minipage}[t]{0.24\textwidth}
\centering
\includegraphics[width=\linewidth]{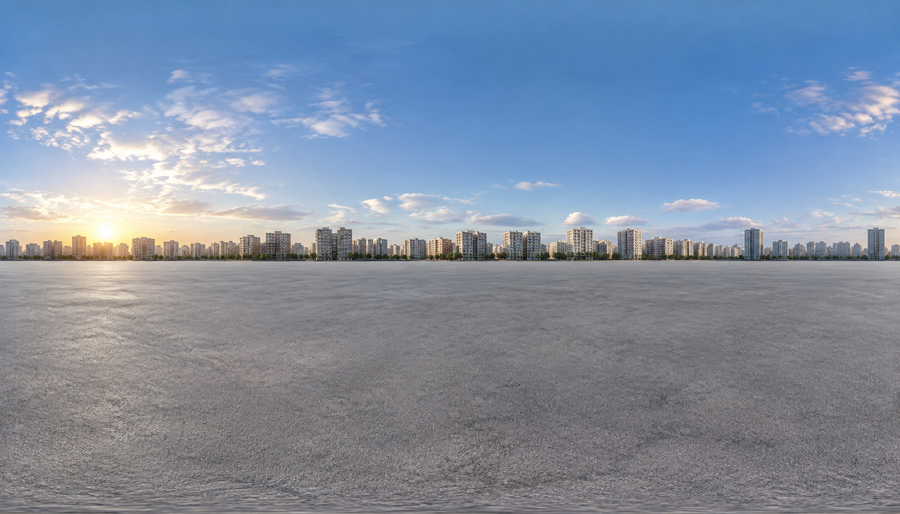}
{\small (d) Sky environment 4\par}
\end{minipage}
\caption{Four sky panoramas with different cloud cover, illumination, surrounding buildings, and ground appearance.}
\label{fig:additional-sky-panoramas}
\end{figure*}

One panorama supplies both the visible sky and the light incident on the scene in Unreal Engine (Figure~\ref{fig:additional-sky-panoramas}). We control their brightness separately.

\paragraph{Sky panorama generation.}
We prompt GPT-Image-2~\cite{OpenAIImage2026} for a photorealistic equirectangular city panorama spanning $360^\circ$ horizontally and $180^\circ$ vertically, with seamless left and right edges. The viewpoint is 1.70~m above ground, with the horizon at 50\% of image height. Continuous groups of 6--12-story residences stand roughly 400--800~m away on the same ground plane. Their bases fall just below the horizon and their facades rise above it. Flat, low-detail ground in the lower half limits foreground occlusion.

\paragraph{Visible sky.}
A two-sided, unlit sky sphere neither casts shadows nor participates in collisions. Its material converts the viewing direction to equirectangular coordinates, scales the sampled color by a brightness multiplier, and feeds the result to the emissive input.

\paragraph{Lighting and exposure.}
We convert the panorama from sRGB to linear RGB, encode it as Radiance HDR, and import it as a TextureCube. A Movable SkyLight uses that cubemap with real-time capture disabled. The agent sets the sky color multiplier, SkyLight intensity, and exposure compensation under fixed manual exposure.

\section{Material and Procedural Texture Generation}
\label{sec:material-generation}

\begin{figure*}[t]
\centering
\includegraphics[width=\textwidth]{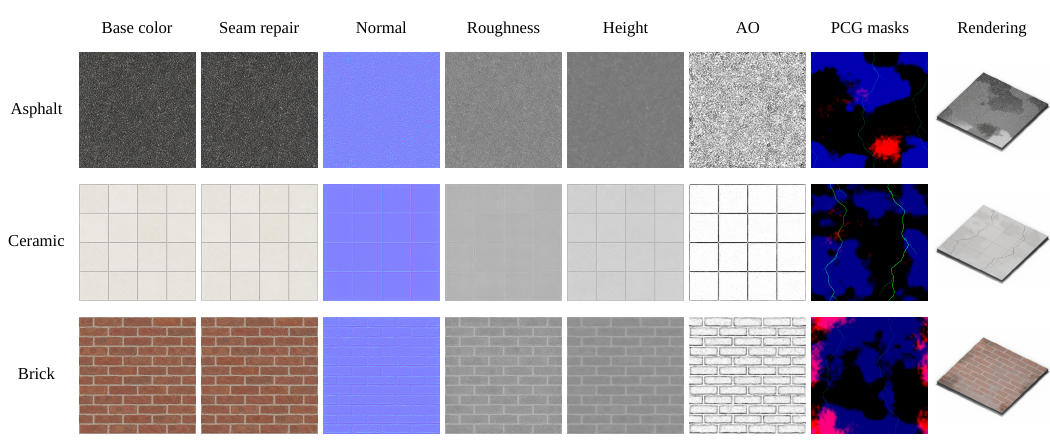}
\caption{\textbf{Asphalt, ceramic tile, and brick} (top to bottom). Columns show initial and repaired base color, normals, roughness, height, ambient occlusion (AO), procedural masks, and the final render. Red, green, and blue encode dust, cracks, and wet patches. The four PBR maps precede procedural effects. We enhance normal and AO contrast only for display and render all materials under common lighting against white.}
\label{fig:material-generation-stages}
\end{figure*}

Material generation (Sec.~\ref{sec:asset_supply}) takes 142.19~s on average. Figure~\ref{fig:material-generation-stages} follows three materials from base color to final render.

\paragraph{Seam repair.}
A circular shift by half the image width and height moves the boundaries of the GPT-Image-2 base color to a central cross. SDXL~\cite{Podell2024sdxl} refines this region with circular boundary handling in both the UNet and VAE. We blend the result through a feathered cross-shaped mask, keep all pixels outside it, and undo the shift to obtain a tileable image.

\paragraph{PBR map processing.}
We apply circular padding before running the PBRify~\cite{KimPBRify} normal, roughness, and height models and crop the outputs back to their original extent. A local horizon estimate on the height field gives AO.

\paragraph{Procedural surface effects.}
Material Maker~\cite{MaterialMaker} combines periodic noise with cracks that join across texture boundaries. Dust changes color, roughness, and accumulation height. Cracks darken and depress the surface. Wet patches darken it, reduce roughness, and soften fine normal detail.

\paragraph{Parameter control and texture mapping.}
The agent uses a reference image, road widths, and surface dimensions to set texture scale, crack width and depth, dust, wetness, and random seed. Roads share one parameter set. Sidewalks can vary by block. We tile base color and PBR maps at a metric scale and distribute weathering across the entire mesh, so large patches do not repeat with each tile.

\section{Procedural Residential Building Generation}
\label{sec:residential-buildings}

\begin{figure*}[t]
    \centering
    \includegraphics[width=0.90\textwidth]{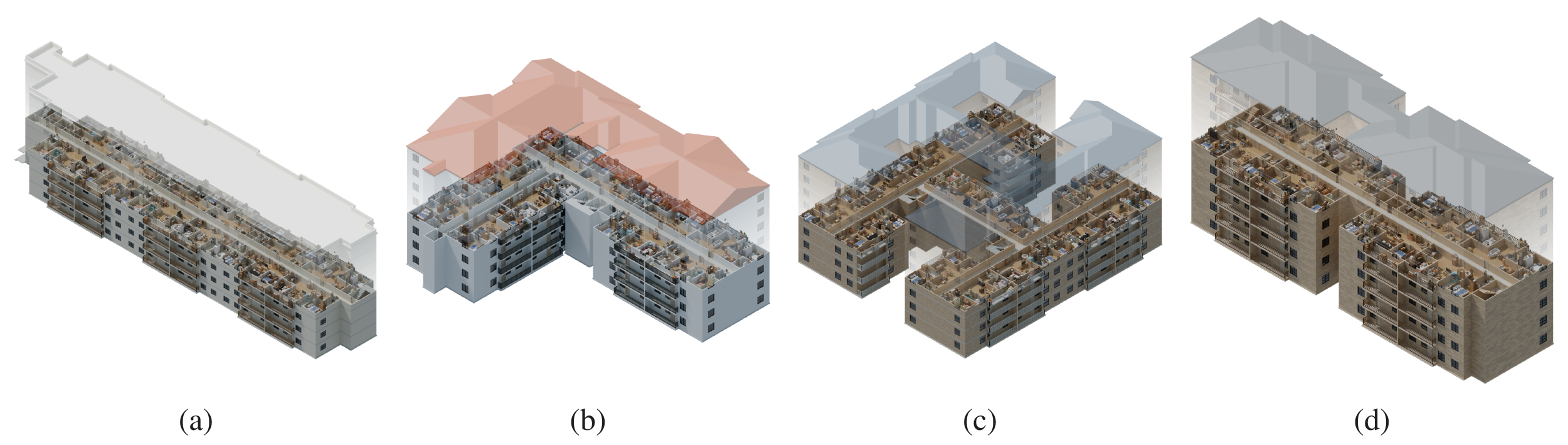}
    \caption{Axonometric cutaways of four generated buildings, each exposing a furnished middle floor.}

    \label{fig:building-examples}
\end{figure*}

The procedure in Sec.~\ref{sec:structure} takes 6.53 minutes per building on average. Mean areas are 15.15~m$^2$ per room, 91.78~m$^2$ per apartment, and 1,293.16~m$^2$ per building floor (Figure~\ref{fig:building-examples}).

\paragraph{Apartment selection and refinement.}
We scale each candidate uniformly to metric dimensions and select three. Given candidate images and references, a refinement agent redraws one or two, keeping room types, counts, and the target area range fixed. We retain the others unchanged and check the revised plans for shared-wall alignment, entrance connectivity, and exterior window feasibility after reflection.

\paragraph{Paired placement and openings.}
We reflect compatible apartments into pairs and repeat the pairs along a corridor. End and corner units can use independent plans. The assembled boundaries determine the walls, doors, and exterior windows.

\paragraph{3D component generation.}
We give walls thickness along their axes and cut openings to door and window dimensions. An appearance agent selects the roof, color palette, wall finishes, and entrance components. Above the ground floor, a wall occupies the exterior entrance position. Doors and windows have independent controls on each floor.

Slabs retain openings for two-flight return stairs with landings and railings and for elevator shafts. Each elevator has a moving car, separate landing doors, and one car button per floor.

\section{3D Asset Generation and Annotation}
\label{sec:asset-generation}

\begin{figure*}[!t]
    \centering
    \begin{minipage}[c]{0.485\textwidth}
        \centering
        \includegraphics[width=\linewidth]{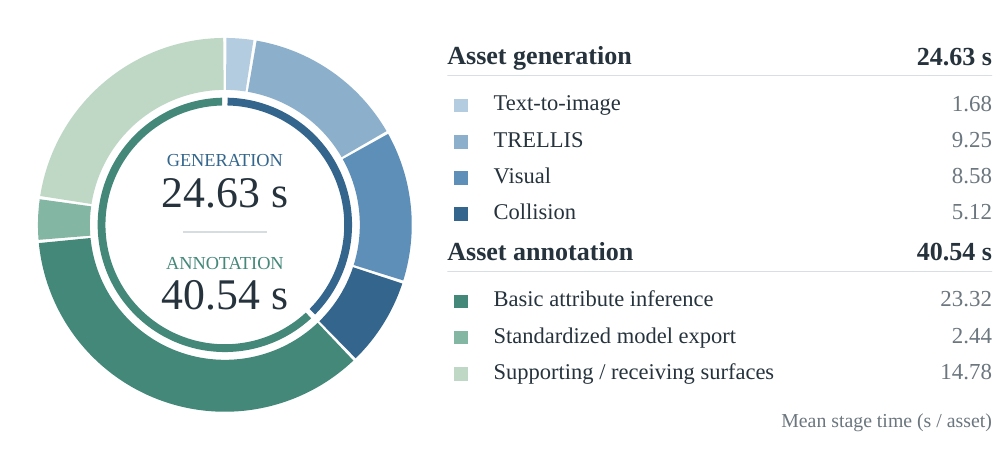}
    \end{minipage}\hfill
    \begin{minipage}[c]{0.505\textwidth}
        \centering
        \includegraphics[width=\linewidth]{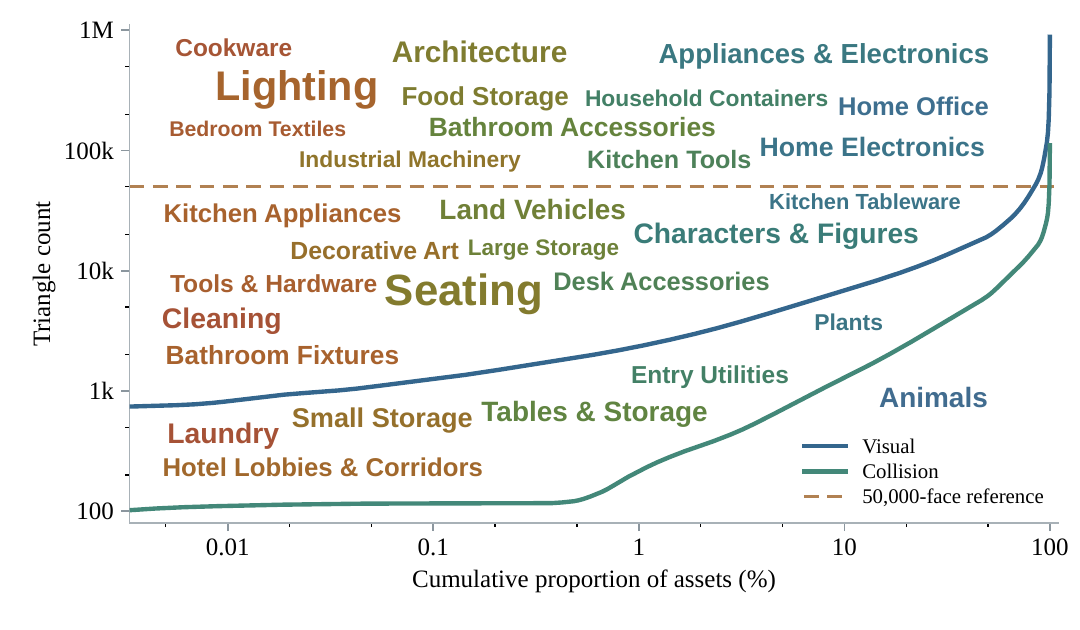}
    \end{minipage}
    \par\smallskip
    \begin{minipage}[t]{0.485\textwidth}
        \centering
        {\small (a) Average stage runtimes}
    \end{minipage}\hfill
    \begin{minipage}[t]{0.505\textwidth}
        \centering
        {\small (b) Mesh complexity and category frequencies}
    \end{minipage}
    \caption{\textbf{Asset processing and complexity.} (a) Mean time per asset at each stage. (b) Smoothed triangle counts for visual and collision meshes, sorted independently on logarithmic axes. The line at 50,000 faces provides a reference. Word size indicates asset count for the 30 most frequent categories.}
    \label{fig:asset-runtime-complexity}
\end{figure*}

The library spans 222 categories and contains over 30,000 assets. Figure~\ref{fig:assets} samples 64 categories. Figure~\ref{fig:asset-runtime-complexity} reports processing times and mesh complexity.

\paragraph{Candidate-image generation and selection.}
FLUX.2 Klein 4B~\cite{BFLKlein2026} generates three $1024\times1024$ candidates with different seeds and four inference steps each. We request a complete, centered object in a front three-quarter view against white, with no text, extra objects, or scenery. The agent selects one image by category, function, appearance, and structural completeness.

\paragraph{3D asset construction.}
We remove the background, crop the image, and run TRELLIS.2 in 512 mode. After filling holes and remeshing, we simplify to an error threshold without a fixed face limit. We process normals, unwrap UVs, and export $2048\times2048$ PBR textures. CuACD~\cite{Shi2026cuacd} limits each convex hull to 60 vertices. The hull count varies with shape complexity.

\paragraph{Attribute annotation and metric standardization.}
From renders along three coordinate axes, the agent estimates orientation, the metric length of the longest bounding-box axis, mass, static and dynamic friction, and restitution in one call. We scale visual and collision meshes uniformly using that length. Coordinates use meters, with $+Z$ up, $-Y$ forward, and the origin at the center of the 3D bounding box.

\paragraph{Retrieval descriptions.}
The selected image can differ from the original prompt. A separate vision-language call describes the visible object in concise English. We encode that description with Qwen3-Embedding-0.6B~\cite{Zhang2025qwen}, using last-token pooling and L2 normalization to obtain a 1,024-dimensional retrieval vector.

\begin{figure*}[!t]
    \centering
    \includegraphics[width=\textwidth]{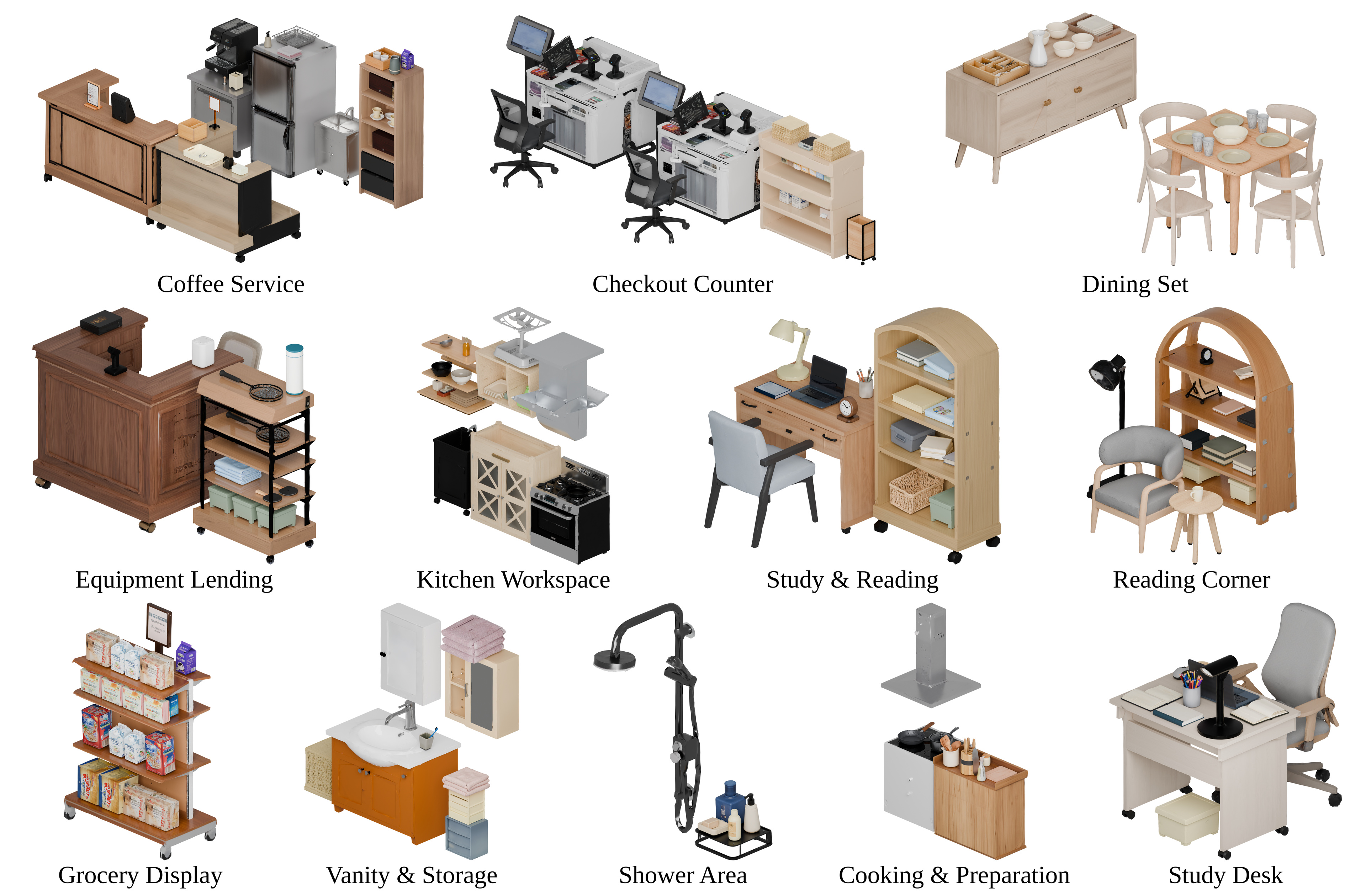}
    \caption{Twelve assembled functional groups from residential layouts and the cafe, sports hall, and supermarket scenes.}
    \label{fig:functional-group-gallery}
\end{figure*}

\begin{figure*}[p]
    \centering
    \includegraphics[width=0.80\textwidth]{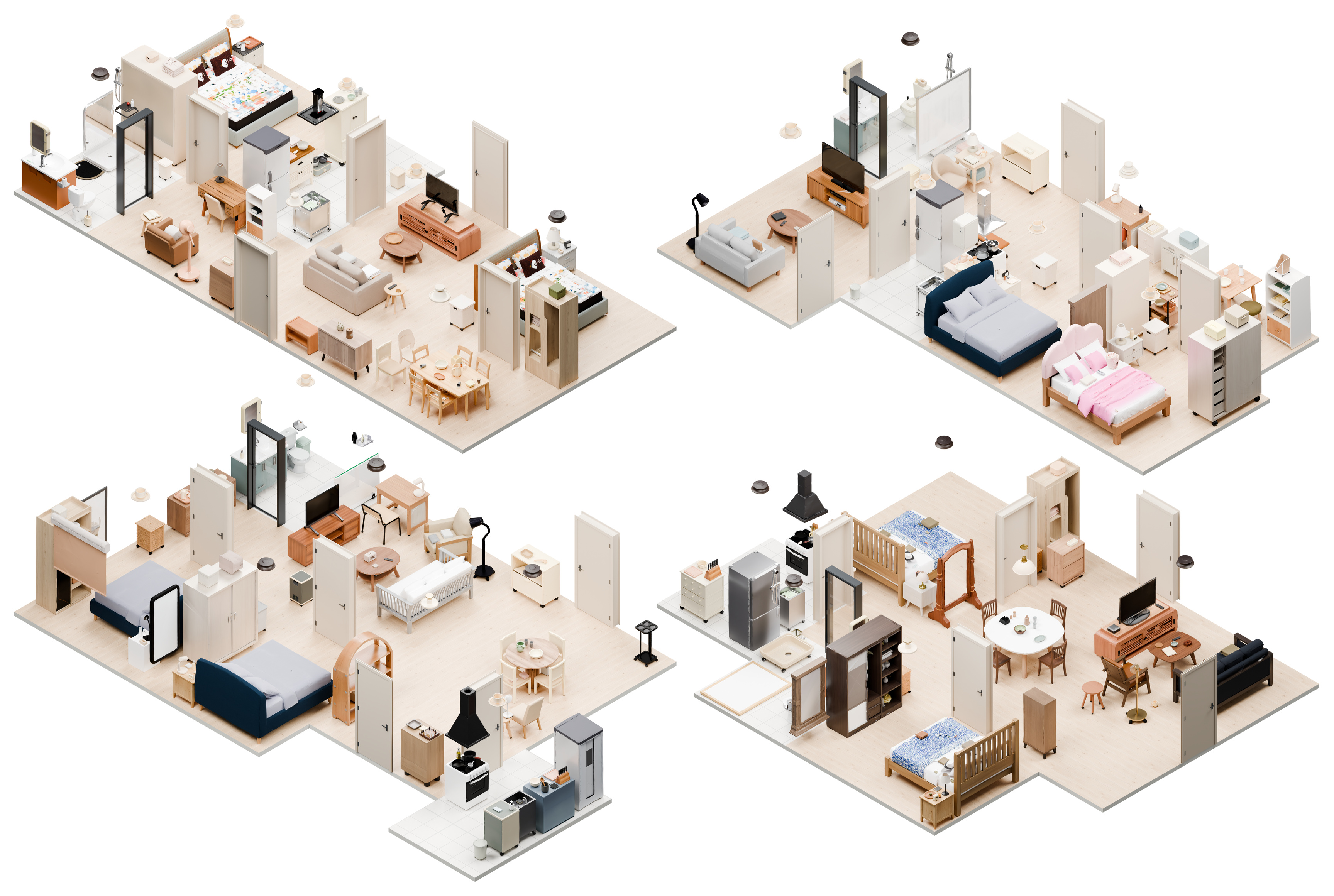}
    \caption{Furnished apartment layouts across four floor-plan types. Ceilings and walls are hidden to reveal the interior arrangements.}
    \label{fig:whole-house-gallery}
    \par\vspace{12pt}
    \includegraphics[width=0.80\textwidth]{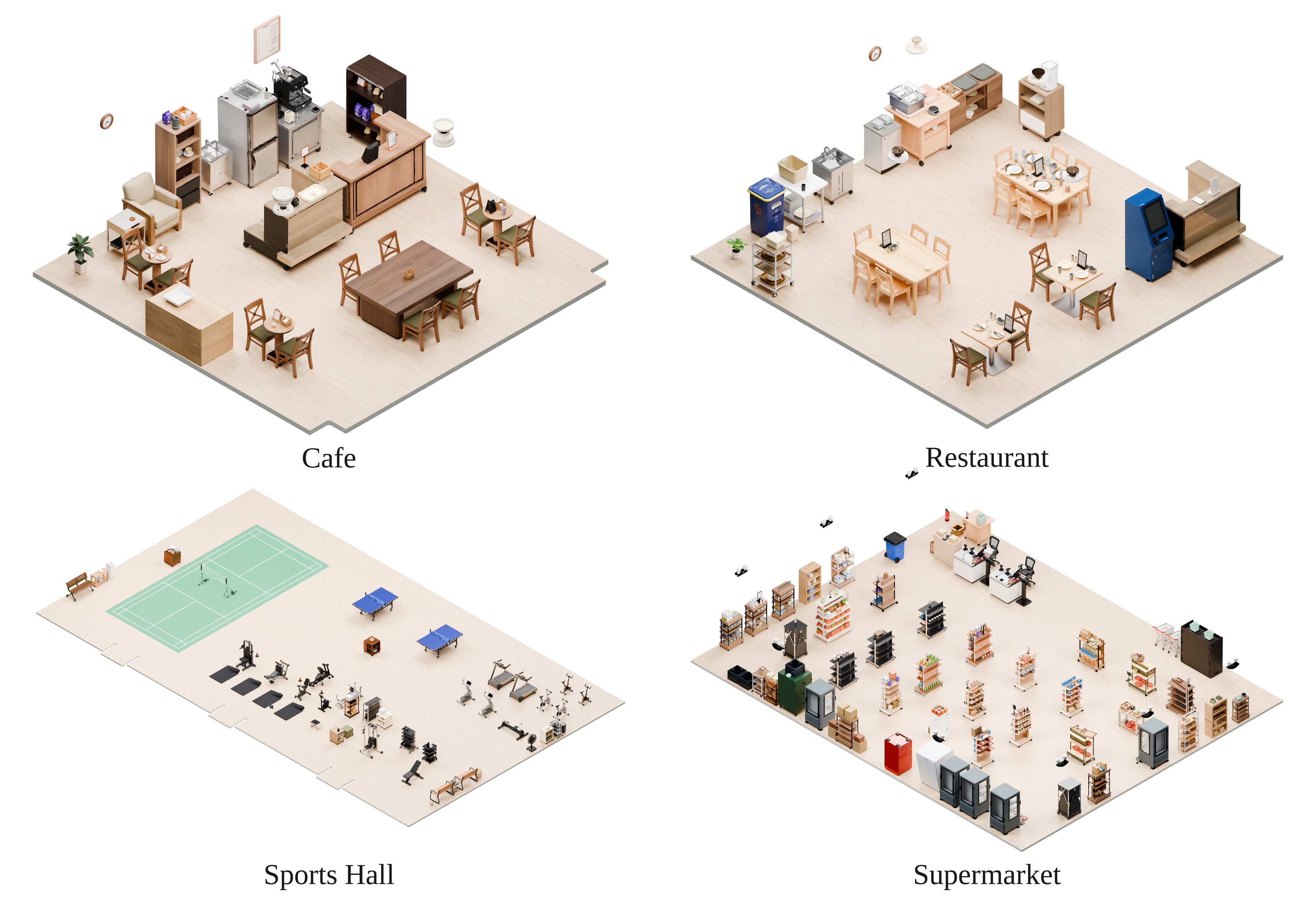}
    \caption{Interior layouts of a cafe, restaurant, sports hall, and supermarket. Ceilings and walls are hidden to reveal the interior arrangements.}
    \label{fig:special-building-layouts}
\end{figure*}

\paragraph{Support and contact-region extraction.}
On the standardized visual mesh, separate routines identify planar surfaces, curved surfaces, rod contacts, and container interiors. The agent uses labeled previews to distinguish installation contacts from surfaces that carry other objects. It selects functional regions such as seats, tabletops, and shelves and excludes purely structural or decorative surfaces.

\paragraph{Usable regions and clearance.}
Rays along each selected surface normal measure clearance. We clip obstructed areas and areas with too little clearance, filter narrow portions, and preserve holes and disconnected components. Samples from the mesh refine the support heights.

\begin{samepage}
\section{Interior Layout Generation}
\label{sec:interior-layout}

The functional groups in Figure~\ref{fig:functional-group-gallery} form local assemblies. Figure~\ref{fig:whole-house-gallery} shows how the room agent combines them across four apartment plans (Sec.~\ref{sec:assembly}).\par
\end{samepage}

\paragraph{Asset retrieval and library expansion.}
For each object description, we retrieve the three closest library entries by cosine similarity using the embedding in Appendix~\ref{sec:asset-generation}. The agent compares images, metric dimensions, support surfaces, and clearances to select assets and isotropic scales. If none fits, the pipeline generates, annotates, describes, and indexes a new asset. A separate model call issues assembly commands after selection.

\paragraph{Support modes and assembly tools.}
Tools place objects on the floor or a specified support, mount them on walls or ceilings, or release them in free fall. The agent can rotate objects and snap them along a direction. Parent identifiers and surface references allow support chains to extend across several levels.

\paragraph{Visual, physical, and accessibility refinement.}
After local assembly, MuJoCo~\cite{Todorov2012mujoco} simulates movable objects with wall and ceiling fixtures held fixed. After room placement, the agent reviews room and group views together in one round and makes local corrections. We check intersections with convex collision parts. Repairs move a group or a branch rooted at a floor-standing object, keeping all supported descendants fixed relative to their parent.

If the numerical access check fails, an annotated top view identifies the failed targets and disconnected passages. The agent can move objects, remove them, or remove some before moving others. We then revalidate the layout.

\paragraph{Support-surface and floor additions.}
After access checks, we recompute usable support regions and vertical clearance. We select the largest 30\% of regions by remaining area for additional objects. Each room enters the collision queue as soon as its addition tasks are ready.

When floor additions are enabled and the numerical checks pass, we choose the room with the largest area reachable from the entrance. Its function, layout, and free space guide the choice of extra groups or standalone objects. Both forms of addition keep existing objects fixed and reuse retrieval, on-demand generation, and assembly.

\section{Other Functional Buildings and Environment Assets}
\label{sec:other-assets}

\paragraph{Other functional buildings.}
The agent models a simple shell in Blender~\cite{BlenderSoftware} from the requested use and appearance, preserving distinctive structural features. It records door locations and room floor polygons as it builds. These data and the design brief drive the layout procedure in Appendix~\ref{sec:interior-layout}. Figure~\ref{fig:special-building-layouts} shows four furnished interiors.

\paragraph{Environment assets.}
Geometry, rendering cost, and dependence on the site determine how we obtain each asset. Dense vegetation meshes from Appendix~\ref{sec:asset-generation} are costly to render, and simplification can erase branches and foliage. We instead select freely available low-poly plants from online libraries and visually check their appearance and detail.

Procedural tools fit fences, gates, and curbs to block boundaries and entrances. The asset pipeline handles self-contained objects of moderate complexity, including streetlights, traffic signals, vehicles, and other public facilities.

\section{Community Assembly and Unreal Engine Integration}
\label{sec:scene-assembly}

\paragraph{Agent planning and building centering.}
The agent selects residential and other buildings for a block (Figure~\ref{fig:community-block-layouts}). A geometric tool aligns their centers across each strip and balances gaps and end margins along it. Translations preserve scale and footprints and must satisfy strip boundaries and building clearances.

\paragraph{Community assembly and layout reuse.}
We construct paths from the transformed positions and orientations of exterior doors (Eq.~\ref{eq:transform}). We check building clearances, route connectivity and width, and alignment among entrance steps, paths, and sidewalks. In the central block of Figure~\ref{fig:community-block-layouts}, every exterior door passes the two-dimensional connectivity check.

Before reusing an apartment, we compare its transformed room polygons with the destination polygons. We apply the same compatibility check to other functional buildings. A reproducible style assignment across floors and neighboring units reduces local repetition. USD transfers geometry, normals, UV coordinates, textures, and material assignments to Unreal Engine.

\paragraph{Runtime rendering and illumination.}
The viewer runs Unreal Engine~\cite{EpicUnreal2026} 5.8.4 with Vulkan on Linux. It groups furniture into 20~m cells and filters instances by a 100~m distance limit, room membership, and visibility through openings. Directional preloading near doors prepares adjacent rooms.

We partition each orthogonal room polygon into non-overlapping rectangles. Each defines a downward-facing area light with luminous flux proportional to its area. We filter lights by distance and room visibility and use local Lumen global illumination and cached Virtual Shadow Maps. A Wine-based shared-memory bridge passes captured frames to DLSS~5~\cite{NVIDIADLSS2026} neural rendering (DLSS NR) for three successive passes in the deployed viewer.

\paragraph{Interaction and pedestrian motion.}
Unreal Engine handles character movement and collisions on level ground, steps, and slopes. Door leaves and handles have independent controls. Elevator controls link floor selection to car movement and door operation.

Pedestrians use local Recast navigation, native path following, reciprocal velocity obstacle (RVO) avoidance, and skeletal walking and idle animations. Routes update as the viewer moves. The viewer maintains three pedestrians within 50~m outdoors and one in the current indoor corridor. The navigation experiments in Sec.~\ref{sec:navigation} use the same movement interfaces with the task-specific settings in Appendix~\ref{sec:navigation-protocol}.

\section{Additional Evaluation Details}
\label{sec:evaluation-metrics}
\subsection{Navigation Protocol}
\label{sec:navigation-protocol}
\begin{figure*}[t]
    \centering
    \begin{minipage}[t]{0.244\textwidth}
        \centering
        \includegraphics[width=\linewidth]{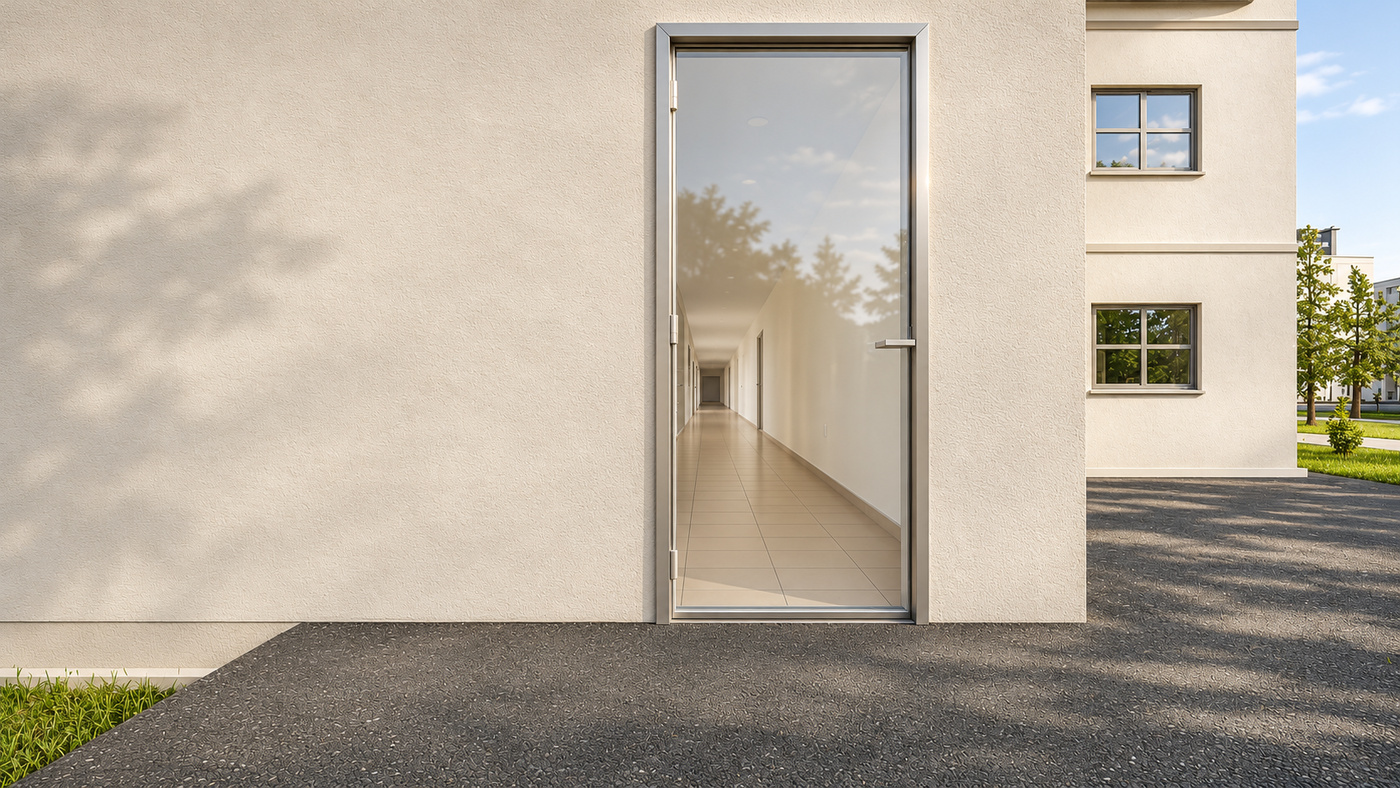}\\[3pt]
        {\scriptsize (a) Building-Entrance Navigation}
    \end{minipage}\hfill
    \begin{minipage}[t]{0.244\textwidth}
        \centering
        \includegraphics[width=\linewidth]{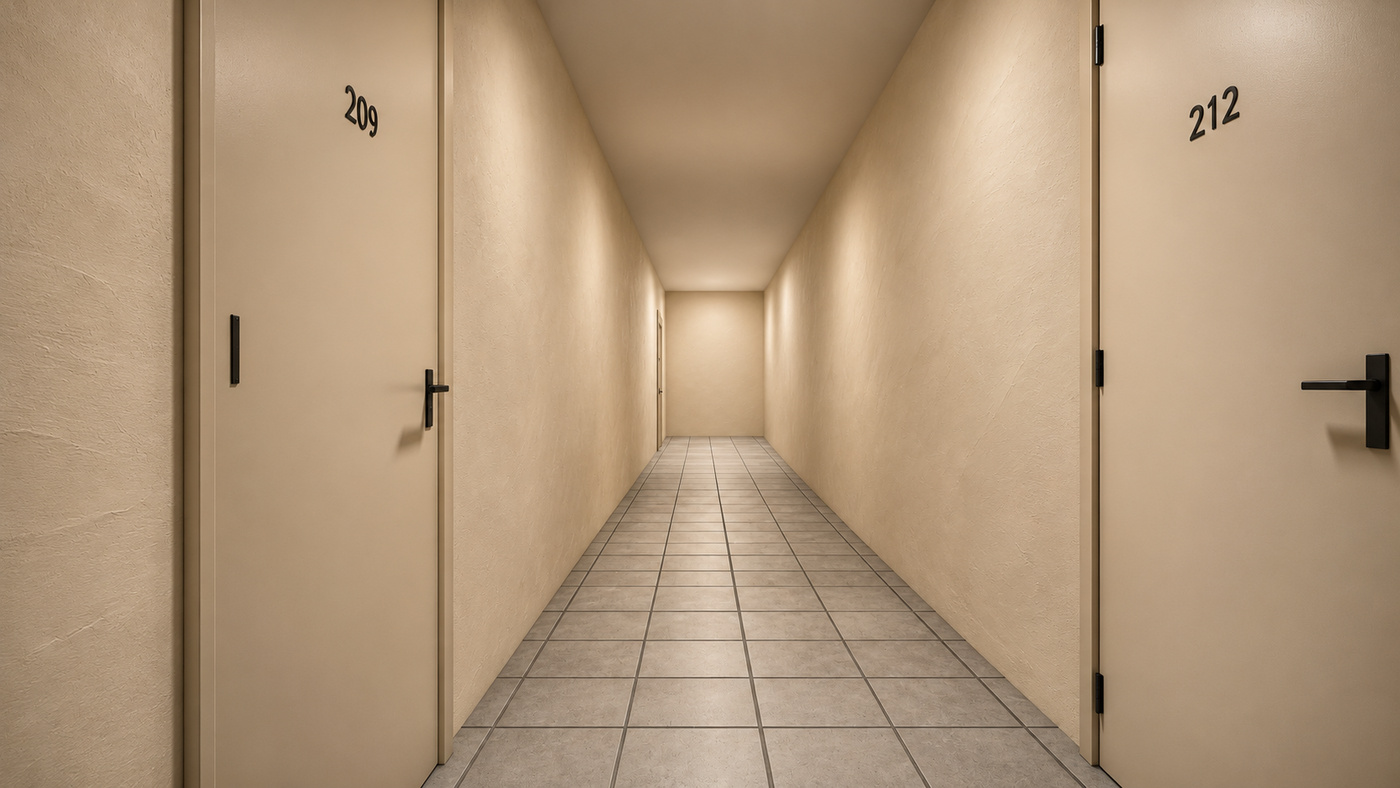}\\[3pt]
        {\scriptsize (b) Unit-Door Navigation}
    \end{minipage}\hfill
    \begin{minipage}[t]{0.244\textwidth}
        \centering
        \includegraphics[width=\linewidth]{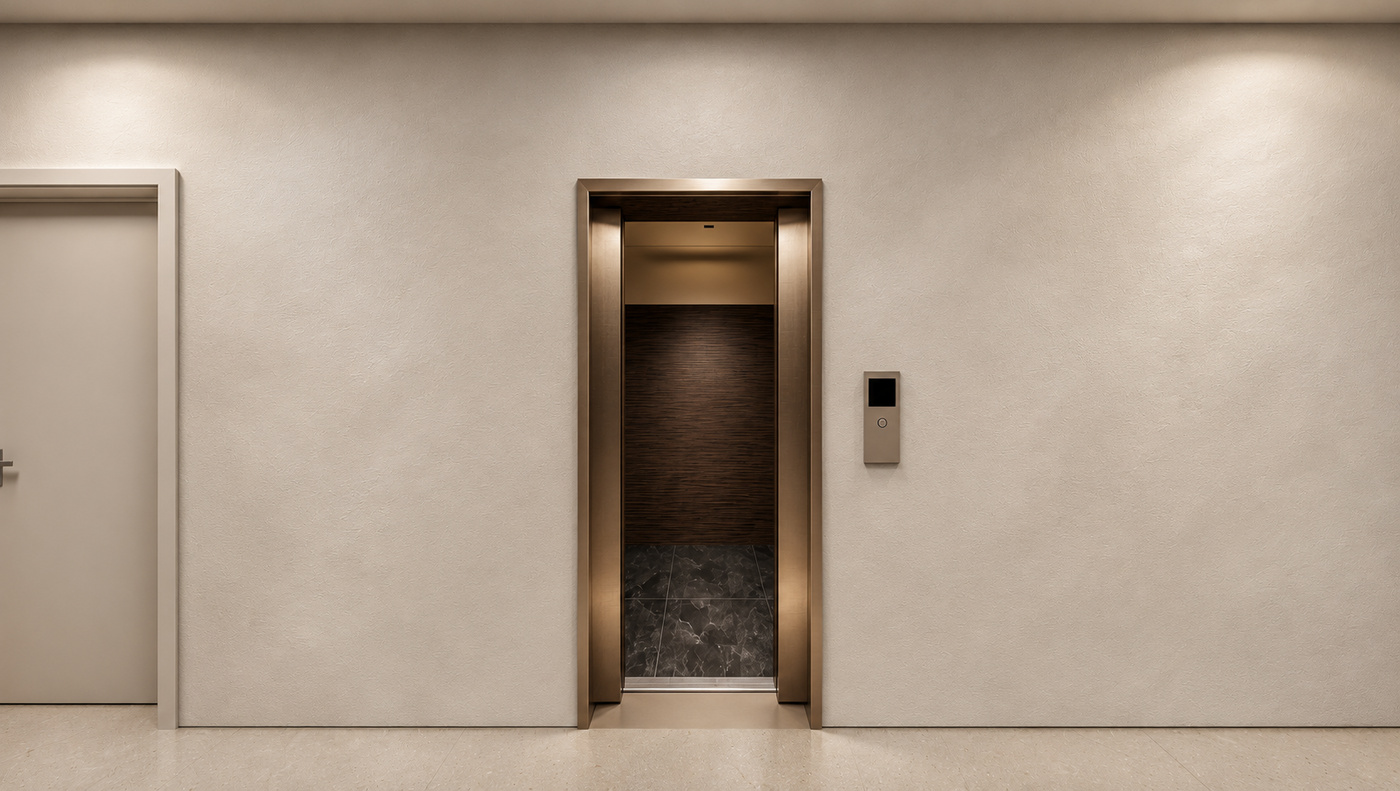}\\[3pt]
        {\scriptsize (c) Floor Transfer}
    \end{minipage}\hfill
    \begin{minipage}[t]{0.244\textwidth}
        \centering
        \includegraphics[width=\linewidth]{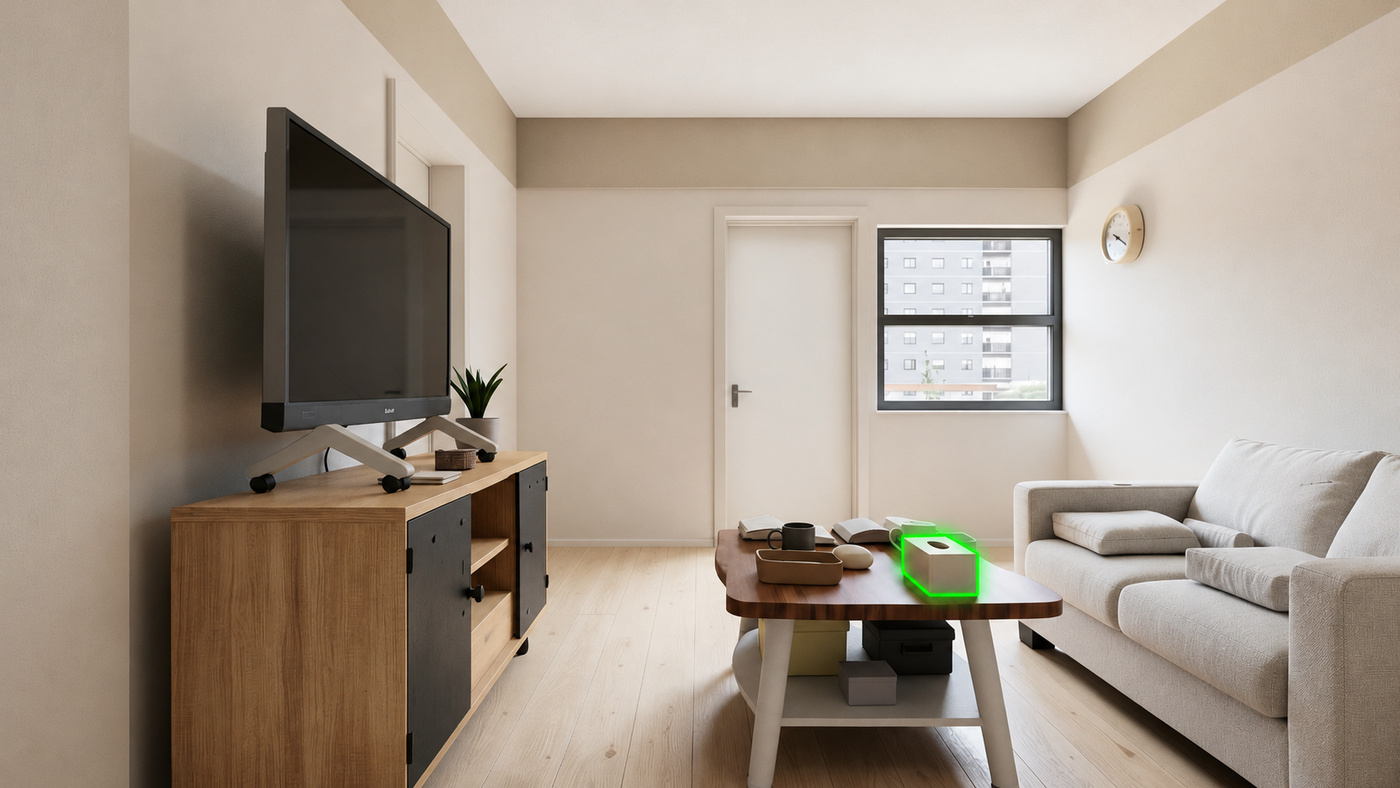}\\[3pt]
        {\scriptsize (d) Object Search}
    \end{minipage}
    \caption{\textbf{First-person observations in the standalone tasks.} Only entrance search (a) includes a map.}
    \label{fig:navigation-task-examples}
\end{figure*}

\begin{table}[!ht]
\centering
\scriptsize
\setlength{\tabcolsep}{0pt}
\begin{tabular*}{\linewidth}{@{\extracolsep{\fill}}ccccc@{}}
\toprule
Agent & Entrance & Floor transfer & Unit door & Object search\\
\midrule
Sol & 850.4 / 277.06 & 608.9 / 59.73 & 807.7 / 63.82 & 740.3 / 19.04\\
Astra & 1150.3 / 339.78 & 707.9 / 58.45 & 809.4 / 80.51 & 887.8 / 23.52\\
DeepSeek & 843.9 / 187.64 & 317.7 / 71.37 & 258.7 / 85.80 & 982.7 / 44.01\\
Kimi & 1194.8 / 207.05 & 1081.3 / 62.21 & 435.4 / 63.10 & 484.4 / 8.03\\
GLM & -- & 242.2 / 60.58 & 156.6 / 56.79 & 67.4 / 5.14\\
\midrule
All agents & 1008.6 / 272.93 & 653.2 / 62.80 & 490.8 / 69.68 & 740.1 / 23.31\\
\bottomrule
\end{tabular*}
\caption{\textbf{Mean time (s) / path length (m) in successful trials.} Time includes inference. The pooled row weights successful trials equally. A dash indicates no successes.}
\label{tab:nav-efficiency}
\end{table}

Agents issue movement and interaction commands in Unreal Engine from first-person images and task text. We withhold numerical coordinates. Agents may cross sidewalks and green spaces and can use stairs or elevators.

\subsubsection{Standalone trials}
Each task uses one configuration in the same building. Repetitions sample behavior at fixed starts. Figure~\ref{fig:navigation-task-examples} shows observations rendered with DLSS~\cite{NVIDIADLSS2026}. Entrance search includes a block map marking the agent and goal, plus an optional local map of radius 25\,m. Agents select speeds from 0.50 to 2.00\,m/s. Reasoning effort is medium for the GPT agents and high for the others.

\paragraph{Arrival and review.}
Automatic checks credit an exterior approach within 1\,m horizontally and less than 1\,m vertically of the entrance, a corridor position within 1\,m of the unit door, arrival in the destination corridor for floor transfer, or a position in the target room within 1.5\,m of the object. The room door starts closed. Of the 43 failures, 36 reached the time limit, one reached a step limit, and six ended with an unaccepted stop. Table~\ref{tab:nav-efficiency} reports time and distance conditional on success.

\subsubsection{Long-horizon trials}
\label{sec:long-protocol}
We chose ten routes within a single block of the community, each leading to a different building. The ten buildings use three distinct templates. The target apartments are on floors 2--7. Each route starts on the street about 15\,m from the target building. We verified that all ten routes were traversable from their designated starting positions to the target objects. Agents receive a single instruction and an outdoor map marking the target building. Indoors they rely on first-person views, action history, and memory. We provide no intermediate directions or resets. Movement speed is capped at 2\,m/s.

\paragraph{Arrival and stopping.}
We check the agent's position at the start of each episode and after each action. Floor arrival requires entering the target floor's corridor or the designated apartment. We verify apartment entry by building, floor, and unit identifiers and room entry by the room polygon. The \emph{Object} stage requires a position inside the target room within 2\,m horizontally of the object center. Success requires an explicit stop there. Simulated time includes movement and waiting. Of 100 episodes, 83 reached the 320-action limit, seven reached the 900\,s limit, and ten ended with an explicit stop.

\subsubsection{Paired route comparisons}
\label{sec:route-diagnostics}
Each agent attempts each route once under Full and once under Simplified (Sec.~\ref{sec:nav-long}). The two runs share the starting pose, target, instruction, map, furniture, GPU, and action and time limits. Each condition runs first in 25 pairs. Table~\ref{tab:nav-pair-overlap} compares progress within pairs. Agents first reached the target floor on exiting the elevator in all 19 Full arrivals and on selecting the floor in all 21 Simplified arrivals. In 11 pairs, both runs reached the target floor. We compare the same number of actions after each arrival, using the shorter remaining sequence in each pair (28--259 actions). Agents entered the designated apartment in three Full and four Simplified runs. They entered other apartments on that floor in zero Full and nine Simplified runs.

\begin{table}[!ht]
\centering
\small
\setlength{\tabcolsep}{2pt}
\begin{tabular*}{\linewidth}{@{\extracolsep{\fill}}ccccc@{}}
\toprule
Stage & Both & Full only & Simplified only & Neither\\
\midrule
Building & 26 & 2 & 20 & 2\\
Floor & 11 & 8 & 10 & 21\\
Apartment & 0 & 6 & 8 & 36\\
Room & 0 & 0 & 2 & 48\\
Object & 0 & 0 & 1 & 49\\
\bottomrule
\end{tabular*}
\caption{\textbf{Stage completion across 50 agent--route pairs.} For each stage in Figure~\ref{fig:nav-progress}b, we count pairs in which both runs, only one run, or neither run reached that stage.}
\label{tab:nav-pair-overlap}
\end{table}

\subsection{Scene Evaluation Protocol}
\paragraph{Scene selection.}
We used public layouts and assets from MolmoSpaces (Holodeck), MansionWorld, SAGE-10k, and the SceneSmith example scenes without rerunning the baselines' open-source generation pipelines. We targeted 20 homes and 100 rooms per method, selecting as many eligible rooms as possible up to the per-category targets in Sec.~\ref{sec:setup}. Counts vary by method and metric.

\paragraph{Rendering and aggregation.}\label{sec:rendering-protocol}
Blender Cycles~\cite{BlenderSoftware} renders $1024\times1024$ images with 32 samples, denoising, and common lighting. We weight rooms equally for room-level quality and geometry and homes equally for generated-scene LAES. Where dispersion is reported, we give the mean and sample standard deviation.

\paragraph{Scoring inputs.}
Q-Align averages four axonometric image scores per generated room. Completeness and SVC use these views plus a top view, while LAES assigns one score from five whole-home views. The visual judge receives images, scoring instructions, and, for room scores, the room type. Both planning and visual evaluation use GPT-6.1 Sol with medium reasoning effort. This shared model can introduce correlated preferences.

For the 100 photographic samples, we keep the GPT scoring configuration and the Q-Align checkpoint, FP16 inference, preprocessing, and quality prompt fixed. We average the four horizontal Q-Align scores within each room before computing the mean and sample standard deviation across rooms. For photographs, the aesthetic score applies to a single room. These samples cannot provide a matched whole-home comparison.

\paragraph{Physical inputs.}\label{sec:physical-estimators}
Static distances and dynamic stability in Table~\ref{tab:physics} use retained inputs for 100 CommunityWeaver, 71 SceneSmith, 78 Holodeck, 100 MANSION, and 100 SAGE rooms. For static queries we keep exported poses without settling or repair. CommunityWeaver and SceneSmith use dedicated convex collision proxies during object placement. These proxies can touch even when the rendered surfaces appear separated. To measure the contacts used for placement, we query the outer surface of the union of each object's convex parts. For Holodeck, MANSION, and SAGE, the room exports used for static evaluation contain only visual triangle meshes, so we measure distances on those meshes.

\paragraph{Penetration.}
For each candidate object pair we query a resolution-256 signed-distance field (SDF) in both directions, using 8,192 area samples and up to 8,192 vertices per direction. In a pilot test, the finite SDF resolution caused small gaps between collision proxies to register as penetrations. We therefore check each pair of native collision proxies for surface intersection and solid containment whenever the SDF indicates penetration. We set the depth to zero only when both tests rule out overlap.

\paragraph{Support separation.}
Downward rays and reviewed geometric relations identify candidate supports. Trimesh/FCL computes the shortest three-dimensional distance to each adopted support, which can differ from vertical falling distance. We measure each link in a support chain independently and exclude wall- and ceiling-mounted subjects. Mean separation takes the minimum over candidates per subject. The separation rate counts valid directed pairs with $d>1$~mm, including adopted finite-floor fallbacks. The same strict threshold applies to asset penetration. SceneSmith lacks native collision geometry for 47 assets, so we exclude them and their affected edges. Eight subjects retain reviewed finite-floor fallback supports.

\paragraph{Out-of-bounds placement.}
For every method we cast downward rays from sampled visual-mesh surfaces to the actual floor of the assigned room (Sec.~\ref{sec:geometry}). An asset is out of bounds if fewer than 99\% of its samples hit that floor. We average the resulting room fractions.

\paragraph{Dynamics.}
Isaac Sim~5.1~\cite{NVIDIAIsaacSim} runs PhysX for 1~s at 60 frames with two physics substeps per frame, independently of the MuJoCo generation checks. Stability requires final displacement at most 0.10~m and rotation at most 0.10~rad. Wall and ceiling fixtures remain static and internal articulation joints stay locked at their exported states.

For dynamics, we recover collision geometry from the source scenes and asset files. CommunityWeaver and SceneSmith retain their native compound colliders. PhysX builds a convex hull for each collision part in Holodeck's USD scenes and each collider stored with MANSION's assets. For movable SAGE objects, we follow the SAGE evaluator~\cite{Xia2026sage} and construct a resolution-256 SDF from each visual mesh.

\paragraph{Geometric traversability.}\label{sec:accessibility-protocol}
We sweep a cylinder of radius 0.30~m and height 1.70~m on 0.05~m voxels within the room polygon. Every edge of the four-neighbor graph of cylinder centers requires a valid full sweep. The cylinder can step over obstacles up to 5~cm high. In Sec.~\ref{sec:assembly}, the generation check starts at the unit entrance and tests paths to designated targets. The room-level measures in Sec.~\ref{sec:accessibility} describe the swept area and adjacency of assets to its largest component.

For room $i$, let $A_{\mathrm{nav},i}$ be the union area of all navigable sweeps and $A_{\mathrm{room},i}$ the room area. We combine the density proxy $D_i=1-A_{\mathrm{nav},i}/A_{\mathrm{room},i}$ and the reachability $R_i$ discussed in Sec.~\ref{sec:accessibility} as $G_i=100\sqrt{D_iR_i}$. Both inputs lie in $[0,1]$. Density includes asset footprints and gaps too narrow for the cylinder. We average $G_i$ over rooms.

\paragraph{Asset richness.}
We divide the number of distinct source assets in each room by its floor area, counting repeated placements of one source once. Table~\ref{tab:cost-richness} averages rooms equally using the same per-method sample counts listed above for physical inputs. Room-type proportions differ across collections and receive no reweighting.

\section{Component Ablations}
\label{sec:component-ablations}

\paragraph{Experimental settings.}
We use the $8\times12$~m modern-minimal case in Sec.~\ref{sec:ablation}. Every variant keeps the architecture, doors, windows, furniture and everyday-object requirements, and GPT-6.1 Sol at medium reasoning effort. We disable only the named component and its dependent operations. All exports follow the evaluation protocols in Appendix~\ref{sec:evaluation-metrics}.

\paragraph{Removing functional groups.}
The agent selects assets independently from a room-level list and assigns each pose and support relation directly in the room. This removes local group planning, joint selection, and group placement. Support annotations and links, MuJoCo, and access feedback remain active, so tabletop objects and multilevel stacks are still possible.

\paragraph{Removing support annotations.}
We remove supporting and receiving surfaces, contact lines, clearance regions, and cavities from model inputs and asset cards. Images, dimensions, local frames, installation types, physical properties, and collision geometry remain available. The agent predicts each child's initial pose in the parent frame. Bounding boxes provide coordinate references only. The program neither searches for a support surface nor snaps the child to one.

\paragraph{Removing the physical toolkit.}
We disable MuJoCo dynamics, engine-dependent 3D collision queries, contact validation, and the repairs they trigger. Directional snapping and free fall also rely on those queries. The agent can still translate and rotate objects and place them on annotated surfaces.

\paragraph{Removing accessibility feedback.}
We compute numerical accessibility but withhold blockage results from visual review, layout repair, and room replanning. Functional groups, support annotations, physical simulation, and collision handling remain active.

\paragraph{Statistics and comparison scope.}
Each removal contributes four runs. We summarize room metrics over 20 rooms and LAES over four homes. The Full row in Table~\ref{tab:ablation} is specific to this plan and style. The collection-level Ours rows in Tables~\ref{tab:quality} and~\ref{tab:accessibility} cover 100 rooms across 20 homes. We report descriptive differences.

\section{Connectivity}
\label{sec:indoor-outdoor-connectivity}
\begin{figure*}[t]
    \centering
    \includegraphics[width=0.85\textwidth]{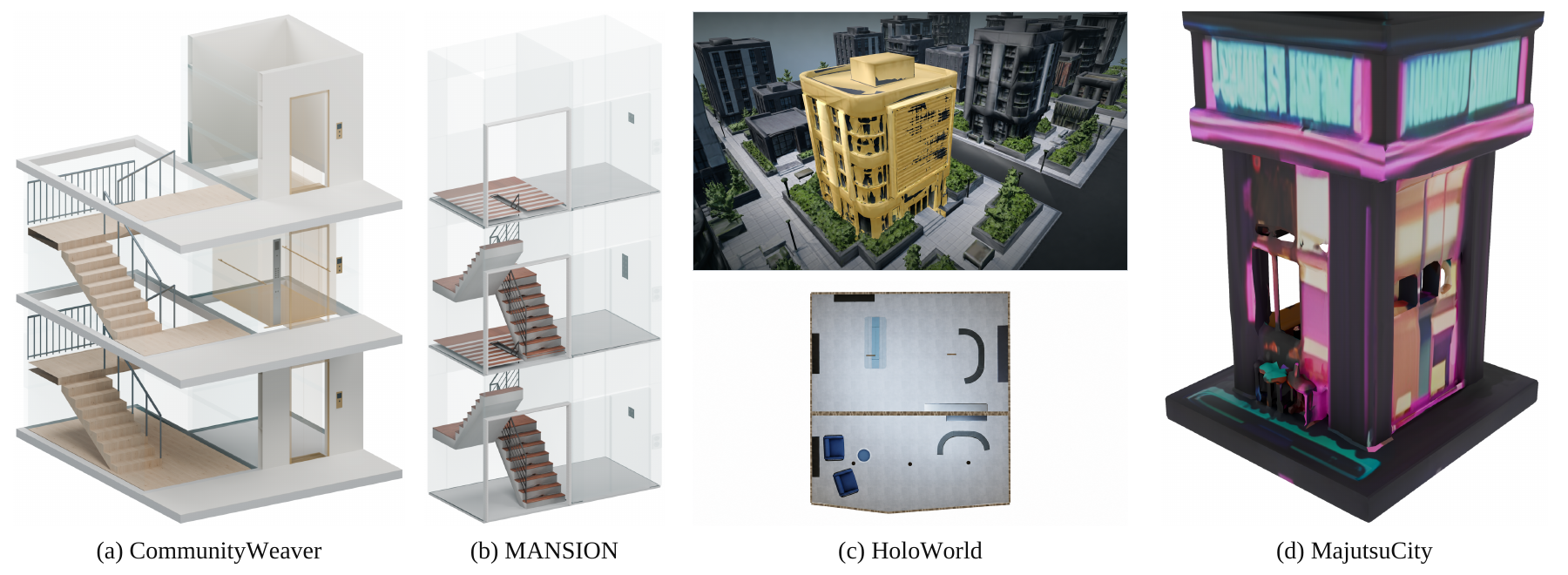}
    \caption{\textbf{Connections between spatial levels.} (a) CommunityWeaver stairs and elevator core. (b) A MANSION export. Transparent walls reveal the passages in (a) and (b). (c) Exterior and interior views from the HoloWorld public demo. (d) The entrance area of a MajutsuCity building.}
    \label{fig:connectivity-comparison}
\end{figure*}

\paragraph{Continuous geometry and interaction.}
Stairs and landings follow story heights, and slab openings align with the stairs and elevator shafts (Figure~\ref{fig:connectivity-comparison}a). Agents can climb between floors or ride a moving car to a landing in the same scene. Exterior paths meet entrances, and apartment doors open onto shared corridors. These continuous passages preserve visibility between indoors and outdoors. Appendix~\ref{sec:scene-assembly} describes the block connectivity check. Section~\ref{sec:nav-long} measures how far agents travel along these paths.

\paragraph{Representative implementations.}
MANSION~\cite{Che2026mansion} plans vertically aligned stairs and elevators. Its documented transition skill reloads the destination floor and relocates the agent. Surfaces cover the vertical passages in the inspected export (Figure~\ref{fig:connectivity-comparison}b). HoloWorld~\cite{Huang2026world} associates interiors with individual buildings. Its public demo switches scenes at entry and exit (panel c). The MajutsuCity~\cite{Huang2025majutsucity} example shows a detailed facade without a clear passage into the interior (panel d). These observations apply to the exports and demonstrations shown.

\section{Multimodal Modeling and Video Reconstruction}
\label{sec:astra-video-models}

\begin{figure*}[t]
    \centering
    \includegraphics[width=\textwidth]{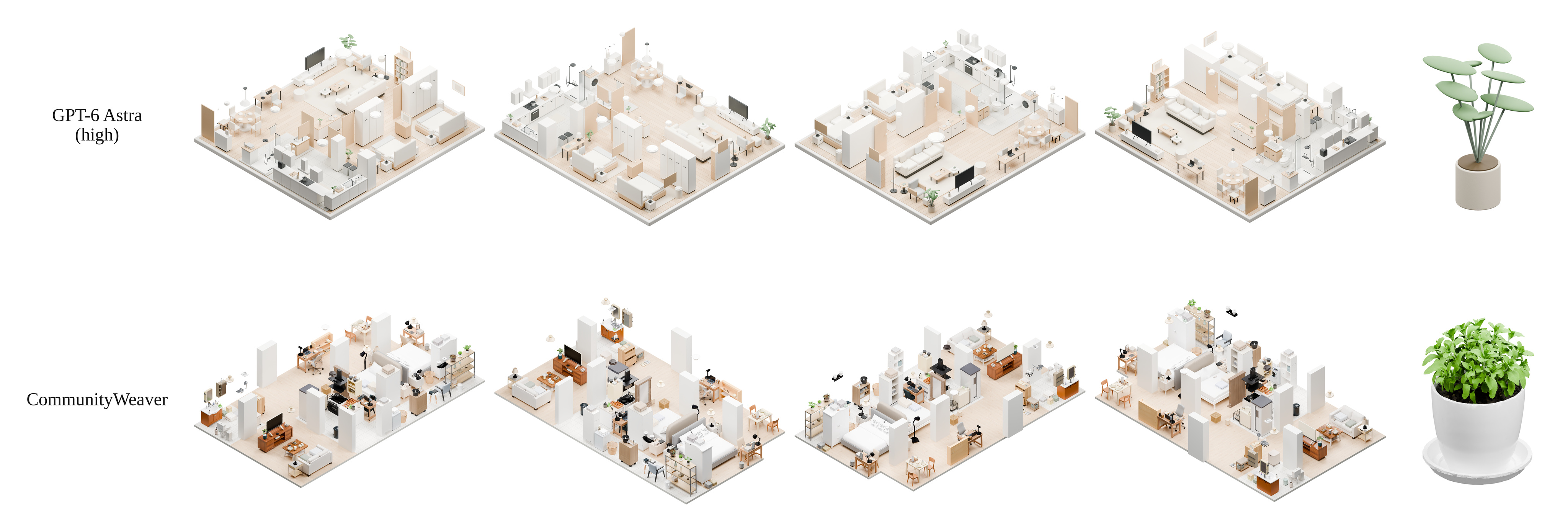}
    \caption{\textbf{GPT-6 Astra (high) and CommunityWeaver.} Each row shows four views of one home with walls and windows hidden. The isolated plants are enlarged independently to reveal shape and appearance.}
    \label{fig:astra-community-comparison}
\end{figure*}

\begin{figure*}[t]
    \centering
    \includegraphics[width=\textwidth]{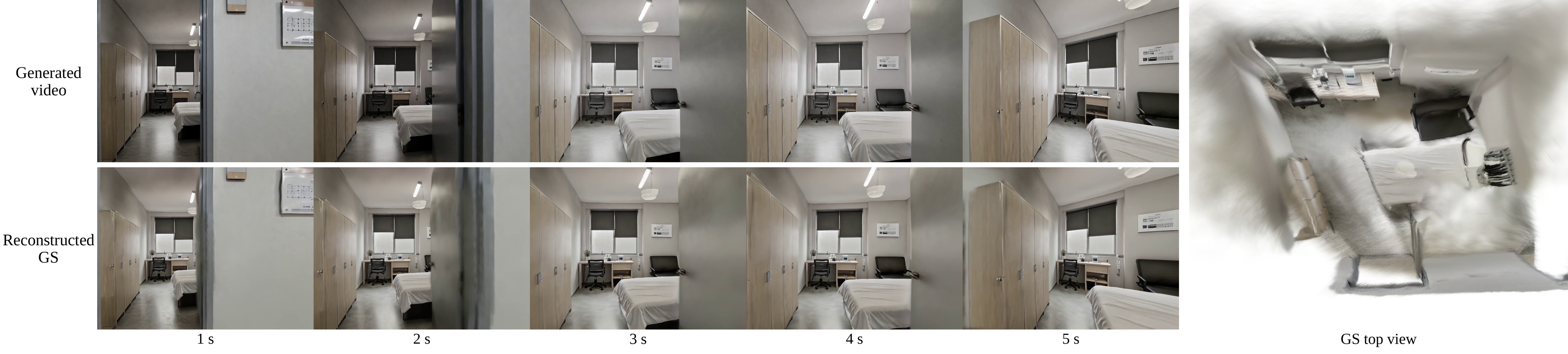}
    \caption{\textbf{Lyra 2.0 walkthrough and 3D Gaussian reconstruction.} Left, generated frames and corresponding renderings, timed from the start of the excerpt. Right, the same reconstruction seen from above with ceiling Gaussians hidden.}
    \label{fig:lyra2-video-gs-comparison}
\end{figure*}

\paragraph{Multimodal agents.}
Multimodal agents can script Blender, inspect renders, and revise editable scenes. Astra's architectural visualization example~\cite{Ricouard2026astra} progresses from a text brief to a furnished home, material refinement, and transfer to a real-time engine. In our example, GPT-6 Astra (high) constructs a multi-room home with furniture and everyday objects in a time comparable to CommunityWeaver (Figure~\ref{fig:astra-community-comparison}).

The room functions are clear, but individual assets often have simple, regular shapes. Astra's plant has a few similar smooth leaves. CommunityWeaver's plant has denser foliage with greater variation in shape and color. An agent can sculpt local geometry, edit surfaces, and create textures, but repeating these operations for each object takes additional iterations. CommunityWeaver uses specialized models for shape and texture generation and assigns selection, spatial organization, and geometric checks to agents.

\paragraph{Video generation models.}
We condition Lyra 2.0~\cite{Shen2026lyra} on an image, text, and a camera trajectory to generate an indoor walkthrough, then reconstruct it with 3D Gaussians. Lyra uses spatial memory and training for drift correction to improve consistency along long trajectories.

Along the camera path, the reconstructed bed, cabinets, textures, and lighting closely resemble the generated frames (Figure~\ref{fig:lyra2-video-gs-comparison}). The overhead view reveals pronounced distortions in the bed and room outline. Cross-view inconsistency, camera or depth estimation, and reconstruction can all contribute to this error. The example alone cannot separate them.

An embodied agent can leave the recorded path. At unseen viewpoints, navigation, obstacle avoidance, and manipulation still depend on the underlying geometry. CommunityWeaver places building geometry and individual meshes in a shared coordinate system, where collisions, support, and access can be checked and the scene edited.

\end{document}